\documentclass[lettersize,journal]{IEEEtran}
\usepackage{algpseudocode}
\usepackage{algorithm}
\usepackage{algorithmicx}  
\usepackage{algpseudocode}
\usepackage{amsmath}
\usepackage{amsmath,bm}
\usepackage{amssymb}
\usepackage{mathrsfs}
\usepackage{bm}
\usepackage{booktabs}
\usepackage{xcolor}
\usepackage{times}
\usepackage{epsfig}
\usepackage{epstopdf}
\usepackage{flafter}
\usepackage{float}
\usepackage{ifthen}
\usepackage{multirow}
\usepackage{makecell} 
\usepackage{pifont}
\usepackage{subfigure}
\usepackage{threeparttable}
\usepackage{url}  
\usepackage{subfigure,graphicx}
\usepackage{float}
\usepackage{color,multirow}
\usepackage{makecell}
\usepackage{url}  
\usepackage{ifthen} 
\usepackage[T1]{fontenc}
\usepackage{graphicx}
\usepackage[colorlinks,linkcolor=red,anchorcolor=gray,citecolor=green,urlcolor=blue]{hyperref}
\usepackage{graphics}
\usepackage{epsfig}
\usepackage{epstopdf}
\usepackage{multirow}
\usepackage{makecell}
\usepackage{booktabs}
\usepackage{verbatim}
\usepackage{indentfirst}
\usepackage{autobreak}
\usepackage{lipsum}
\usepackage{graphicx}
\usepackage{subfigure}
\usepackage{cite}
\usepackage{hyperref}
\usepackage{verbatim}
\usepackage{booktabs}

\usepackage{mathtools} %

\makeatother

\usepackage{amsthm}

\newtheoremstyle{mytheorem}
{8pt}            
{8pt}            
{\itshape}       
{}               
{\bfseries}      
{.}              
{0.5em}          
{}               

\theoremstyle{mytheorem}

\newtheorem{theorem}{Theorem}
\theoremstyle{definition}
\newtheorem{definition}{Definition}

\begin{document}

\title{Gaussian–Hermite Continuous Fields for Multi-Dimensional Data Processing
}

\author{Hao Peng, 
	Ting-Zhu Huang, 
	Xi-Le Zhao, 
	Wei-Hao Wu, 
	and Michael K. Ng
	\thanks{This research is supported by National Key R\&D Program of China (2025YFA1016400), NSFC (No. 12371456), Sichuan Science and Technology Program (No.  2024NSFSC0038). \emph{(Corresponding authors: Ting-Zhu Huang and Xi-Le Zhao.)}}
	\thanks{Hao Peng, Ting-Zhu Huang, Xi-Le Zhao, and Wei-Hao Wu are with the School of Mathematical Sciences, University of Electronic Science and Technology of China, Chengdu 611731, China (e-mail: haopeng428@126.com; tingzhuhuang@126.com; xlzhao122003@163.com; weihaowu99@163.com).
	}
	\thanks{Michael K. Ng is with the Department of Mathematics, Hong Kong Baptist
		University, Kowloon Tong, Hong Kong (E-mail: michael-ng@hkbu.edu.hk).
	}
}

\maketitle
\begin{abstract}
	Discrete tensor representations have long served as core primitives for multi-dimensional data processing, yet their intrinsically discrete nature inevitably limits representational expressivity and irregular adaptation capability. To break this limitation, we propose powerful and versatile Gaussian–Hermite Continuous Fields (GHCF)—a continuous, frequency-aware functional representation that goes beyond the confines of discrete tensor representations. Specifically, the multivariate function underlying observed data is compactly factorized into simple one-dimensional and two-dimensional functional factor fields. Each factor field is represented by an orthogonal Gaussian–Hermite function family, composed of Gaussian primitives and their derivatives, amenable to accurate representation across a wide spectrum of frequency components especially for tricky high-frequency components. We theoretically establish the principled grounding of GHCF on its approximation capacity. Empowered with the suggested GHCF, we developed GHCF grounded models on a broad set of multi-dimensional data tasks, including fusion, reconstruction, and completion (on and beyond meshgrids). Extensive experiments show that GHCF consistently delivers superior multi-dimensional representation quality in both cross-task and cross-modal scenarios, highlighting its potential as a new representational paradigm.

\end{abstract}


\section{Introduction}

\IEEEPARstart{R}ecently, the rapid advancement of sensing and data acquisition technologies has led to an increasing amount of multi-dimensional~ data\cite{hong2026hyperspectral}, including color images~\cite{xu2023deep}, videos~\cite{nie2016comprehensive}, multispectral and hyperspectral images~\cite{shi2026multidimensional, vivone2023multispectral}, medical imaging data~\cite{gao2023hierarchical}, and spatial transcriptomics~\cite{song2023gntd}. These data are inherently high-dimensional and exhibit complex correlations across different modes, such as spatial, spectral, temporal, and genetic dimensions. Simply flattening or vectorizing such multi-dimensional data often fails to preserve their intrinsic structures, leading to degraded performance and limited interpretability. Therefore, developing effective representations that can faithfully capture the underlying structure of multi-dimensional data remains a fundamental challenge.

\begin{figure}[!htb]
	\centering
	\includegraphics[width=0.95\linewidth]{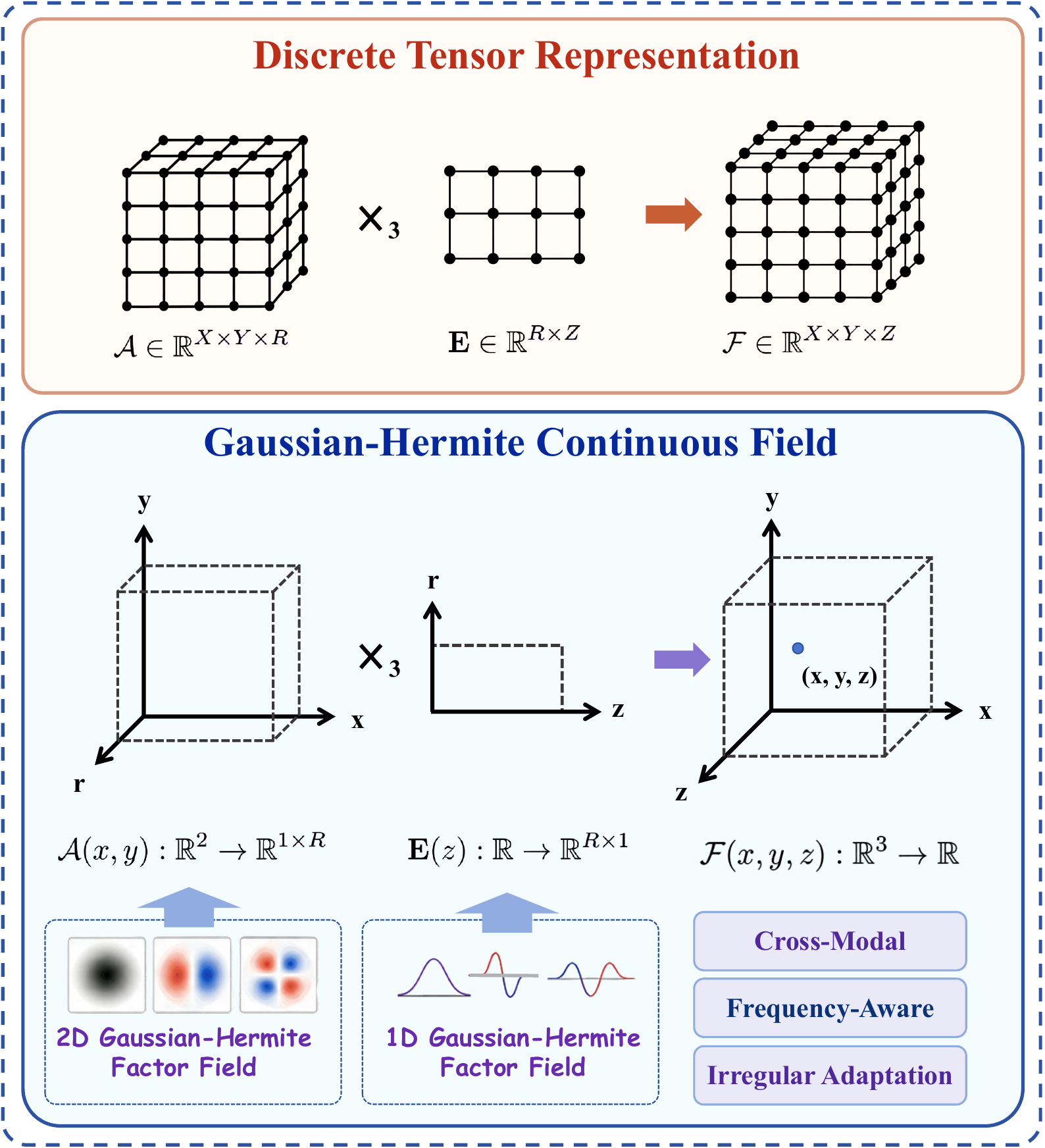}
	\caption{The Gaussian-Hermite Continuous Field (GHCF) is a powerful representation beyond discrete tensor representations, which is realized by an elaborately designed orthogonal Gaussian–Hermite function family. }
	\label{fig:motivation1}
	\vspace{-1em}
\end{figure}

\begin{figure}[!htb]
	\centering
	\includegraphics[width=0.97\linewidth]{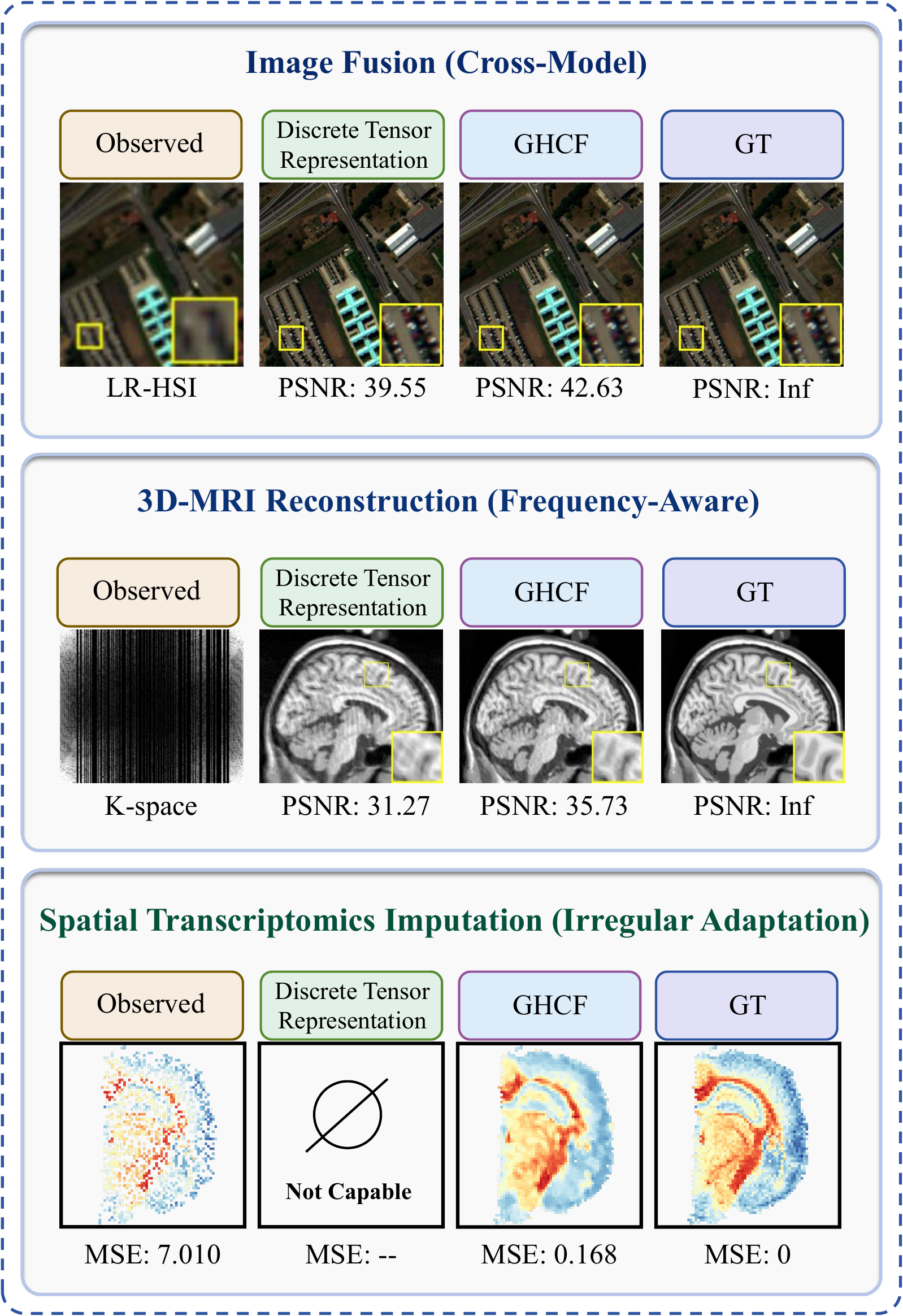}\vspace{-0.5em}
	\caption{The continuous GHCF is versatile for general multi-dimensional data processing problems on or beyond meshgrids, enjoying cross-modal fusion, frequency-aware reconstruction, and irregular adaptation capabilities.}
	\label{fig:motivation2}
	\vspace{-1em}
\end{figure}

Low-rank tensor modeling provides a classical and widely adopted paradigm for multi-dimensional data processing~\cite{han2023tensor,zhang2021low}. Specific methods include the CANDECOMP/PARAFAC (CP) decomposition~\cite{hitchcock1927expression}, which expresses a tensor as a sum of rank-one outer products~\cite{zhao2015bayesian}, and the Tucker decomposition~\cite{tucker1966some}, which decomposes a tensor into a core tensor multiplied by factor matrices along each mode.  Beyond these classical formulations, a rich family of tensor modeling approaches has been developed based on tensor network decompositions. Representative examples include the tensor train (TT) decomposition~\cite{oseledets2011tensor}, the tensor ring (TR) decomposition~\cite{zhao2016tensor}, and fully-connected tensor network (FCTN) decomposition~\cite{zheng2021fully}. In addition, the tensor singular value decomposition (t-SVD)~\cite{braman2010third, kilmer2011factorization} has emerged as an effective tool for multi-dimensional data processing, as it preserves the intrinsic tensor structure under lower-dimensional matricization-based transformations~\cite{kilmer2013third}. Overall, these traditional tensor representations have become fundamental tools for multi-dimensional data processing~\cite{xu2020hyperspectral}.

With the rapid development of deep learning, neural network-based methods have been increasingly investigated for learning expressive data representations~\cite{sze2017efficient}. Recent advances have further integrated traditional tensor modelings with deep neural representations, enabling more expressive representation frameworks for multi-dimensional data. Building on this idea, recent low-rank tensor factorization frameworks have embedded deep neural networks into tensor decomposition schemes, enabling unsupervised learning of compact low-rank structures for multi-dimensional image processing~\cite{luo2022hlrtf}. In addition, diffusion models have also been introduced for modeling low-rank subspaces due to their impressive generative capabilities and strong capability in modeling complex data distributions~\cite{zhu2025self}. Moreover, pioneering works~\cite{luo2023low, wang2025hyperspectral} have incorporated implicit neural representations (INRs) into tensor decomposition, further extending the representational capacity of tensor models. 

However, despite these advances, most existing methods remain fundamentally constrained by their reliance on fixed sampling grids, i.e., discrete tensor representations~\cite{shen2025dual}. Furthermore, due to their dependence on deep neural networks as black-box approximators, these approaches often suffer from spectral bias~\cite{rahaman2019spectral,zhi2020frequency}, which tends to favor low-frequency components while suppressing high-frequency details. As a consequence, fine-grained structures may not be faithfully represented, and the interpretability of the learned representations is still limited. It therefore remains a significant and open challenge to develop representation methods that go beyond the discrete tensor modeling paradigm while simultaneously ensuring interpretability and strong expressive power.

To meet this challenge, we propose Gaussian-Hermite Continuous Fields (GHCF), a versatile and frequency-aware continuous representation paradigm for multi-dimensional data that transcends the limitations of discrete tensor representations, see Fig. \ref{fig:motivation1}. Instead of directly modeling data as discrete tensors defined on fixed grids, this paradigm reformulates multi-dimensional data as continuous fields defined over coordinate domains, where the underlying data structure is characterized by a multivariate function that maps coordinates to corresponding values. Furthermore, we factorize the underlying multivariate function into one-dimensional and two-dimensional continuous functional factor fields, where each factor field is represented by elaborately designed Gaussian-Hermite function family. This design combines the compactness of tensor factorization with the flexibility of continuous representations, enabling efficient modeling of high-dimensional data while maintaining clear physical interpretability. 

At the heart of GHCF lies the construction of a mathematically principled and structured continuous function space induced by the Gaussian–Hermite function family, which consists of Gaussian primitives and their derivatives. Different from conventional implicit neural representations that rely on black-box neural networks, the proposed Gaussian-Hermite functions provide explicit analytical forms and inherent multi-frequency modeling capability. Concretely, the various-order derivatives of Gaussian functions naturally introduce different frequency components while preserving the localization and smoothness properties. Through this formulation, we establish a general continuous representation paradigm for multi-dimensional data, offering both clear physical interpretability and strong expressive capability, see Fig. \ref{fig:motivation2}.

The main contributions of this work are summarized as follows:
\begin{itemize}
	\item To move beyond the intrinsic limitations of discrete tensor representations, we propose Gaussian-Hermite Continuous Fields (GHCF), a versatile continuous representation paradigm that directly models the multivariate functions underlying multi-dimensional data, providing strong expressive capability and explicit functional interpretability.

	\item We construct GHCF using an orthogonal Gaussian-Hermite function family composed of Gaussian primitives and their derivatives, yielding an explicit and frequency-aware continuous function space. We further establish a universal approximation theorem to guarantee its approximation capacity and show that the weighted orthogonality of the basis functions enables effective characterization of diverse frequency components, particularly challenging high-frequency details.

	\item We introduce a low-dimensional functional factorization that compactly decomposes the underlying multivariate function into one-dimensional and two-dimensional factor fields, significantly reducing representation complexity while retaining expressive power. Based on this compact formulation, GHCF can be flexibly instantiated for diverse multi-dimensional data tasks, including fusion, reconstruction, and completion, with extensive experiments demonstrating its powerful representational capabilities in cross-task and cross-modal scenarios.

\end{itemize}

The remainder of this article proceeds as follows. 
Section \ref{sec_Related} introduces related works. 
Section \ref{sec_model} presents the GHCF model and its Gaussian--Hermite construction.
Section \ref{sec_exp} reports the experimental results.
Section \ref{sec_discussion} provides further discussions. 
Section \ref{sec_con} concludes this paper.

\section{Related Work}\label{sec_Related}
\subsection{Multi-Dimensional Data Processing}
Multi-dimensional data play a fundamental role in a wide range of scientific
and engineering applications, including video analysis, remote sensing, medical imaging, and computational photography. However, during acquisition and transmission, multi-dimensional data often suffer from various degradations due to unavoidable interference and unpredictable conditions. Therefore, constructing an expressive representation is essential for faithfully
capturing the intrinsic structures of multi-dimensional data and improving the
performance of various processing tasks~\cite{wang2023robustness}.

Existing multi-dimensional data processing methods can be broadly categorized
into model-based representation methods and deep learning-based representation
methods~\cite{chen2025learning}. Model-based methods typically formulate multi-dimensional data processing as an optimization problem by integrating physical observation models with manually designed priors or regularization terms. Representative
hand-crafted priors include sparsity~\cite{xie2017kronecker}, total variation (TV)~\cite{wang2017hyperspectral}, smoothness~\cite{peng2022exact}, and low-rankness~\cite{qiu2024robust}, which explicitly characterize specific structural assumptions of the underlying data. Among these approaches, tensor decomposition has emerged as a classical and widely adopted framework for multi-dimensional data
processing by exploiting the intrinsic low-rank correlations across different
dimensions~\cite{wang2023guaranteed}. However, model-based representation methods heavily depend on predefined priors and manually designed regularization terms, which may limit their flexibility and expressive capability when modeling complex and diverse multi-dimensional data.

\begin{figure*}[!htb]
	\centering
	\includegraphics[width=0.95\linewidth]{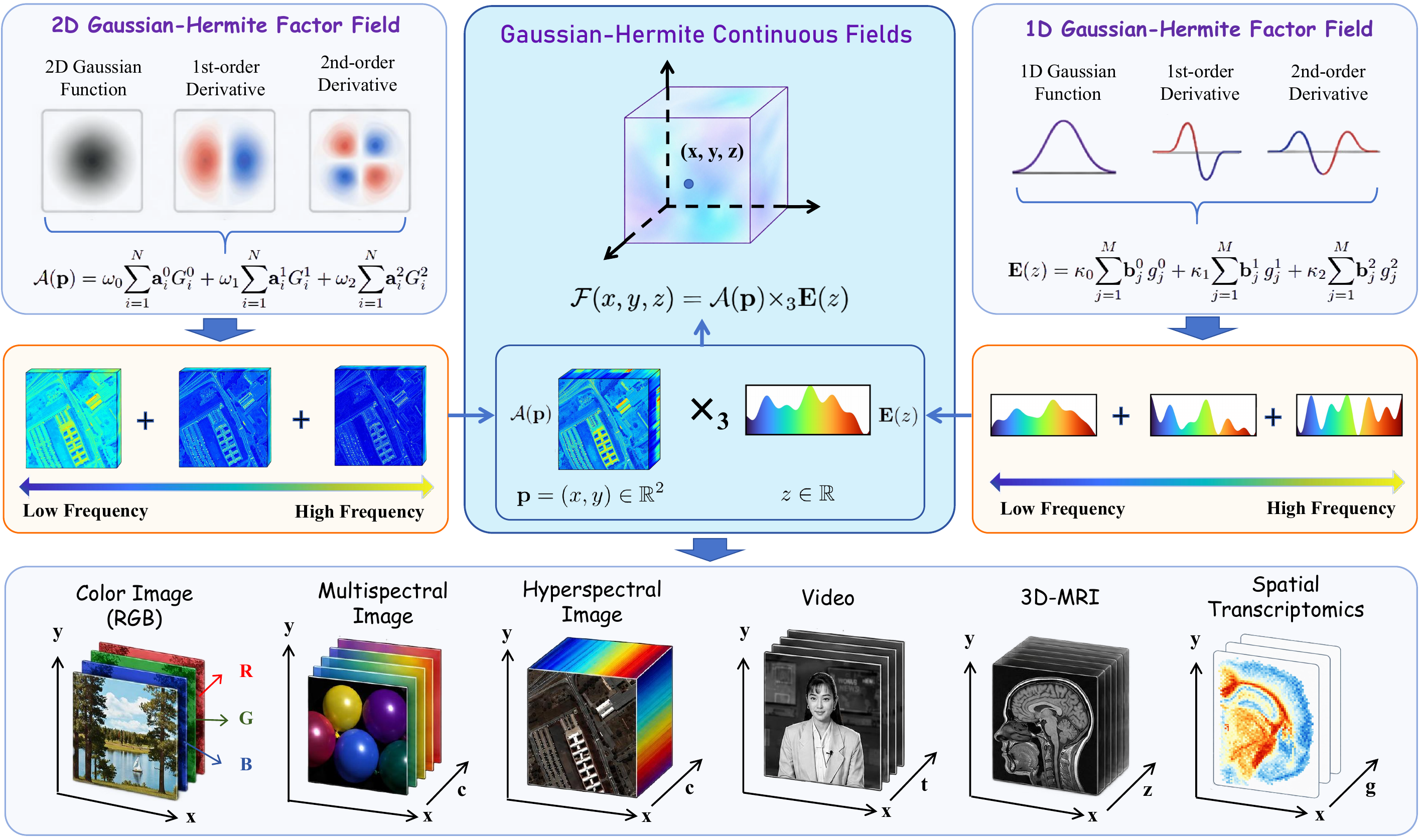}
	\caption{Diagram of the proposed Gaussian-Hermite Continuous Fields (GHCF). GHCF factorizes multi-dimensional data into a 2D Gaussian-Hermite factor field and a 1D Gaussian-Hermite factor field, whose Gaussian functions and their derivatives characterize information across different frequency components, providing a unified continuous representation for diverse multi-dimensional data. }
	\label{fig:workflow}
	\vspace{-1em}
\end{figure*}

Recent studies have integrated deep neural networks with tensor decomposition frameworks to enhance nonlinear representation capability~\cite{ma2026low}. By replacing handcrafted factor matrices with neural networks, these approaches enable more flexible latent feature learning and improve reconstruction performance in various inverse problems~\cite{chen2025low}. Furthermore, generative models, including diffusion-based approaches~\cite{zhu2025self}, have recently been explored for modeling complex distributions of multi-dimensional data. These methods provide powerful priors for reconstruction and generation by learning high-dimensional data manifolds. Although deep neural networks improve the flexibility of representation learning, most of them still operate on discretely sampled observations and cannot fully characterize the underlying continuous structures of real-world signals. In comparison, our GHCF provides a more faithful description of real-world signals while achieving flexible and interpretable
continuous representation beyond conventional discrete tensor paradigms.

\subsection{Continuous Representation}
Continuous representations aim to model multi-dimensional data as functions
defined over continuous coordinate domains rather than discrete samples on
fixed grids. This has also led to the development of implicit neural representations (INRs)~\cite{sitzmann2020implicit}, which model multi-dimensional data through neural networks that map coordinates to corresponding values. To further improve the capability of INRs for high-dimensional data representation, recent studies have combined implicit neural functions with tensor factorization. For example, LRTFR~\cite{luo2023low} integrates low-rank tensor decomposition with neural representations by parameterizing tensor factors with implicit functions, achieving compact and flexible multi-dimensional representation. CLoRF~\cite{wang2025hyperspectral} models spatial and spectral components through two separate neural representations, combining low-rank priors with the continuity of implicit functions for hyperspectral image fusion.

Meanwhile, Gaussian splatting (GS)~\cite{kerbl20233d} represents signals or scenes as a collection of anisotropic Gaussian primitives, where each primitive is parameterized by interpretable attributes, such as position, covariance, and feature values. Originally developed for real-time 3D scene reconstruction, GS has been further extended to 2D image representation, where discrete pixels are replaced by Gaussian primitives~\cite{zhang2024gaussianimage}. GaussianVideo~\cite{lee2025gaussianvideo} implements video representation and compression by dynamically deforming Gaussian primitives. Recent work has also extended GS to hyperspectral data compression~\cite{li2025lor}, enabling efficient compression with minimal loss of reconstruction quality. Despite these advances, mainstream GS formulations remain constrained by the limited expressiveness of conventional Gaussian primitives and their insufficient characterization of the intrinsic structures underlying multi-dimensional data.

In contrast, GHCF generalizes conventional Gaussian primitives into a structured Gaussian–Hermite function family. Its approximation capability is theoretically established, while the inherent weighted orthogonality of the basis functions enables different frequency components to be represented with limited redundancy. By further embedding these multivariate functions into low-dimensional functional factor fields, GHCF achieves a compact yet expressive representation and consistently strong performance across diverse multi-dimensional data processing tasks.

\section{METHODOLOGY}\label{sec_model}

In this section, we first introduce some preliminaries. Next, we construct the Gaussian-Hermite function family, and establish its orthogonality and the universal approximation theorem. Then we instantiate it for Gaussian-Hermite Continuous Field (GHCF) with one-dimensional and two-dimensional functional factor fields, and finally instantiate it for several multi-dimensional recovery tasks. The key idea is to keep a continuous field as the generator and change only the task-specific observation operator in the fidelity term.

\subsection{Preliminaries}
This subsection defines the notation and preliminaries used in this article. Scalars, vectors, matrices, and tensors are denoted by lowercase letters (e.g., $x$), boldface lowercase letters (e.g., $\mathbf{x}$), boldface capital letters (e.g., $\mathbf{X}$), calligraphic letters (e.g., $\mathcal{X}$), respectively. For an $N$th-order tensor $\mathcal{X}\in \mathbb{R}^{I_{1} \times I_2 \times \cdots \times I_N}$, we employ $\mathcal{X}{({i_1, \cdots, i_N})}$ to denote the element in position $(i_1, \cdots, i_N)$, and similarly for vectors and matrices, i.e., $\mathbf{x}{({i})}$ and $\mathbf{X}{({i_1, i_2})}$. The $\ell_1$ norm $\lVert \mathcal{X} \rVert_{1}$ is defined as $\sum_{i_1, \cdots, i_N} \lvert \mathcal{X}{({i_1, \cdots, i_N})} \rvert$ and the Frobenius norm $\lVert \mathcal{X} \rVert_F$ is defined as $\lVert \mathcal{X} \rVert_F=({\sum_{i_1, \cdots, i_N}|\mathcal{X}{({i_1, \cdots, i_N})})|^2})^{1/2}$.

\begin{definition}[Mode-k Fold and Unfold~\cite{TDApp}]
	\label{mode-k unfolding}
	The mode-$k$ unfold for an $N$th-order tensor $\mathcal{X} \in \mathbb{R}^{I_{1} \times I_{2} \times \cdots \times I_{N}}$ is denoted by $\mathbf{X}_{(k)} \in \mathbb{R}^{I_{k} \times I_{1} \cdots I_{k-1}I_{k+1} \cdots I_{N}}$. Concretely, the element $\mathcal{X}\left(i_{1}, \!i_{2}, \!\cdots, \!i_{N}\right)$ of tensor $\mathcal{X}$ maps to $\mathbf{X}_{(k)}$ in position $\left(i_{k}, i_1\!+\!\sum_{s=2, s \neq k}^{N}\left(i_{s}\!-\!1\right) \prod_{m=1, m \neq k}^{s-1} I_{m}\right)$. Mode-$k$ fold is represented by $\mathcal{X}=\operatorname{Fold}_k(\mathbf{X}_{(k)})$, which is the inverse operation of the mode-$k$ unfold.
	
\end{definition}

\begin{definition}[Mode-k Product~\cite{TDApp}]
	\label{Mode-kr Product}
	The mode-$k$ product of an $N$th-order tensor $\mathcal{X} \in \mathbb{R}^{I_{1} \times I_{2} \times \cdots \times I_{N}}$ and a matrix $\mathbf{A} \in \mathbb{R}^{J \times I_k} $ is defined as
	\begin{equation}
		\begin{aligned}
			\mathcal{Y} &= \mathcal{X} \times_{k} \mathbf{A} \\&= \operatorname{Fold}_k(\mathbf{A}\mathbf{X}_{(k)}) \in \mathbb{R}^{I_1 \times \cdots \times I_{k-1} \times J \times I_{k+1} \times \cdots \times I_N}, 					
		\end{aligned}
	\end{equation}
	where the element $\mathcal{Y}(i_1,\cdots, i_{k-1},j,i_{k+1},\cdots, i_N)$ is 
	$\sum_{i_k=1}^{I_k} \mathcal{X}(i_1,i_2,\cdots,i_N) \mathbf{A}(j,i_k)$.
	\vspace{-0.5em}
\end{definition}

\subsection{Family of Gaussian-Hermite Functions}

In this subsection, we construct a Gaussian-Hermite function family by combining Gaussian primitives with their derivatives. Consider the one-dimensional Gaussian
\begin{equation}
	g(z;\mu,\sigma)
	= \exp\!\left(-\frac{(z-\mu)^2}{2\sigma^2}\right),
	\qquad
	\xi = \frac{z-\mu}{\sigma}.
\end{equation}
The Hermite polynomials~\cite{siegman1973hermite} are defined as
\begin{equation}
	H_t(\xi)
	= (-1)^t \exp\!\left(\frac{\xi^2}{2}\right)
	\frac{d^t}{d\xi^t}
	\exp\!\left(-\frac{\xi^2}{2}\right), t=0,1,2,\ldots,
	\label{Hermite polynomials}
\end{equation}
with $H_0(\xi)=1$, $H_1(\xi)=\xi$, and $H_2(\xi)=\xi^2-1$.
For the standardized Gaussian $g(\xi)=\exp(-\xi^2/2)$, its derivatives satisfy
\begin{equation}
	g^t(\xi)
	:= \frac{d^t}{d\xi^t}g(\xi)
	= (-1)^t H_t(\xi)g(\xi), t=0,1,2,\ldots.
	\label{1d basis}
\end{equation}

Combining Gaussian primitives with their derivative components enriches the representation of local variations while retaining a shared geometric parameterization. The resulting functions form the basis for the continuous factor fields developed in Sec.~\ref{sec:spatial-gh} and Sec.~\ref{sec:auxiliary coordinate-gh}, with their weighted orthogonality and approximation properties established below.

\begin{theorem}[Properties of the Gaussian–Hermite Function Family]
	Let  $g(\xi) = \exp\!\left(-\frac{\xi^2}{2}\right)$ be a Gaussian function, the corresponding derivatives of $t$-th order can be expressed as $g^{(t)}(\xi) = \frac{d^t}{d\xi^t} g(\xi),(t=0,1,2,\dots) $
	and the Hermite polynomials $H_t(\xi)$ defined as $H_t(\xi) = (-1)^t \exp\!\left(\frac{\xi^2}{2}\right) \frac{d^t}{d\xi^t} \exp\!\left(-\frac{\xi^2}{2}\right)$.
	Then the following hold:
	\begin{enumerate}
		\item For all $t\geq 0$, the $t$-th derivative of a Gaussian function admits a closed-form representation involving the $t$-th Hermite polynomial. Based on this representation, the $t$-th derivative of Gaussian function is referred to as the \emph{Gaussian–Hermite function}:
		\begin{equation}
			\begin{aligned}
				g^{t}(\xi) = g^{(t)}(\xi) = (-1)^t H_t(\xi)\cdot g(\xi),(t=0,1,2,\dots) .
			\end{aligned}
			\label{Gaussian–Hermite function}  
		\end{equation}
		\item For any $m,n\geq 0$, the Gaussian–Hermite functions $\{ g^{t} \}_{t\geq 0}$ are orthogonal with respect to the weight function $\phi(\xi) = \exp\!\left(\frac{\xi^2}{2}\right)$ in the weighted Hilbert space $L^2(\mathbb{R}, \exp\!\left(\frac{\xi^2}{2}\right)dx)$ and the inner product with weight function $\phi(\xi)$ satisfies:
		\begin{equation}
			\begin{aligned}
				\int_{-\infty}^{\infty} g^{m}(\xi)\, g^{n}(\xi) \phi(\xi) d\xi=(-1)^{m+n}n! \sqrt{2\pi}\delta_{mn}
			\end{aligned}
			\label{orthogonal}  
		\end{equation}
		where \begin{equation}
			\delta_{mn} =
			\begin{cases}
				1, & m = n, \\[6pt]
				0, & m \neq n.
			\end{cases}
		\end{equation}
		
	\end{enumerate}
\end{theorem}

The above theorem reveals that the Gaussian-Hermite function family not only inherits the localization property of Gaussian functions but also introduces higher-order structural variations through their derivatives. The weighted orthogonality further indicates that different basis components can capture distinct functional patterns. Building upon these properties, we next show that the proposed Gaussian-Hermite function family forms a universal approximating system, ensuring that the resulting representation is capable of characterizing arbitrary continuous functions.

\begin{theorem}[Universal Approximation Theorem for the Gaussian-Hermite Function Family]\label{GH_universal_approximation}
Suppose that $K\subset\mathbb{R}^{d}$ is a compact set and let
$T\in\mathbb{N}_{0}$ be an arbitrary but fixed maximum
derivative order. For any continuous function $f\in C(K)$ and any $\varepsilon>0$, there exist a finite integer $M$, coefficients $c^{t}_{j}\in\mathbb{R}$, centers $\boldsymbol{\mu}_{j}\in\mathbb{R}^{d}$, scales $\sigma_{j}>0$, and the \emph{Gaussian–Hermite functions} $\{ g^{t} \}_{t\geq 0}$ such that
\begin{equation}
	\sup_{\boldsymbol{x}\in K}
	\left|
	f(\boldsymbol{x})
	-
	\sum_{t=0}^{T}
	\sum_{j=1}^{M}
	c^{t}_{j}
	g^{t}
	(\boldsymbol{x};
	\boldsymbol{\mu}_{j},\sigma_{j})
	\right|
	<\varepsilon.
	\label{eq:gh_uat_conclusion}
\end{equation}

Moreover, the scale can be chosen as any fixed $\sigma>0$, and all Gaussian–Hermite functions in the constructed approximation can share this common scale. 
\end{theorem}

These theoretical results validate the Gaussian-Hermite function family as a
powerful basis for constructing expressive yet compact representations. With
the guaranteed approximation capability and well-defined analytical
properties, this function family provides a principled foundation for modeling
complex underlying fields.\footnote{The proofs are placed in supplementary material.}

\subsection{Gaussian-Hermite Continuous Fields}
\label{sec:ghcf}
Building upon the theoretically established Gaussian--Hermite function family,
we develop a novel Gaussian-Hermite Continuous Fields (GHCF) for modeling high-dimensional data. Specifically, the proposed GHCF is formulated as a continuous representation before specifying its two-dimensional and one-dimensional functional factor fields. Let $\mathbf{p}=(x,y)^\top\in\mathcal{P}\subset\mathbb{R}^2$ denote the two-dimensional coordinate and $z\in\mathcal{Z}\subset\mathbb{R}$ denote the one-dimensional coordinate, such as a spectral band, colour channel, or temporal frame. Multi-dimensional data are treated as samples from an underlying continuous field $\mathcal{F}:\mathcal{P}\times\mathcal{Z}\rightarrow\mathbb{R}$. GHCF represents this field as
\begin{equation}
	{\mathcal{F}}_{\Theta}(x,y,z)
	= \mathcal{A}(\mathbf{p};\theta_{\mathcal{A}}) {\times_3} \mathbf{E}(z;\theta_{\mathbf{E}}),
	\label{eq:ghcf_scalar}
\end{equation}
where $\mathcal{A}$ is a two-dimensional functional factor field, $\mathbf{E}$ is a one-dimensional functional factor field, $R$ is the latent rank, and $\Theta=\{\theta_{\mathcal{A}},\theta_{\mathbf{E}}\}$ collects all learnable parameters. When ${\mathcal{F}}_{\Theta}$ is sampled on a finite coordinate set $\Gamma=\{(\mathbf{p},z)\}$, it yields a tensor ${\mathcal{X}}_{\Theta}=\mathcal{S}_{\Gamma}[{\mathcal{F}}_{\Theta}]$. GHCF can therefore be viewed as a continuous counterpart of low-rank tensor factorization: the sampled tensor is low-rank through the factor dimension $r$, while the factors remain continuous functions that can be queried at arbitrary coordinates.

For a generic inverse problem, let $\{\mathcal{O}_k\}_{k=1}^{K}$ denote a set of observations generated from the same underlying multi-dimensional field through different observation operators $\{\mathcal{H}_k\}_{k=1}^{K}$. The inverse problem is therefore interpreted as recovering a shared latent continuous field from one or multiple incomplete, degraded, or irregular observations, the corresponding GHCF model is written as
\begin{equation}
	\min_{\Theta}\;
	\sum_{k=1}^{K}
	\left\|
	\mathcal{H}_k
	\big(
	\mathcal{S}_{\Gamma}[{\mathcal{F}}_{\Theta}]
	\big)
	-
	\mathcal{O}_k
	\right\|_F^2
	+
	\lambda \mathcal{R}({\mathcal{F}}_{\Theta}),
	\label{eq:general_ghcf}
\end{equation}
where $\mathcal{R}$ denotes an optional task-dependent regularizer. Here, all observations are linked to the same latent continuous field ${\mathcal{F}}_{\Theta}$, while different degradation or sensing processes are characterized by their corresponding observation operators. This formulation provides a unified view of a broad class of inverse problems: single-observation tasks, such as completion, denoising, and MRI reconstruction, correspond to $K=1$, whereas multi-observation tasks, such as HSI-MSI fusion, can be naturally modeled with $K>1$.

Therefore, GHCF keeps the same Gaussian-Hermite Continuous Field as the underlying representation, while only the observation operators and data-consistency terms are adapted according to the specific inverse problem. The workflow of the proposed GHCF is illustrated in Fig. \ref{fig:workflow}.

\begin{figure}[!htb]
	\centering
	\includegraphics[width=0.97\linewidth]{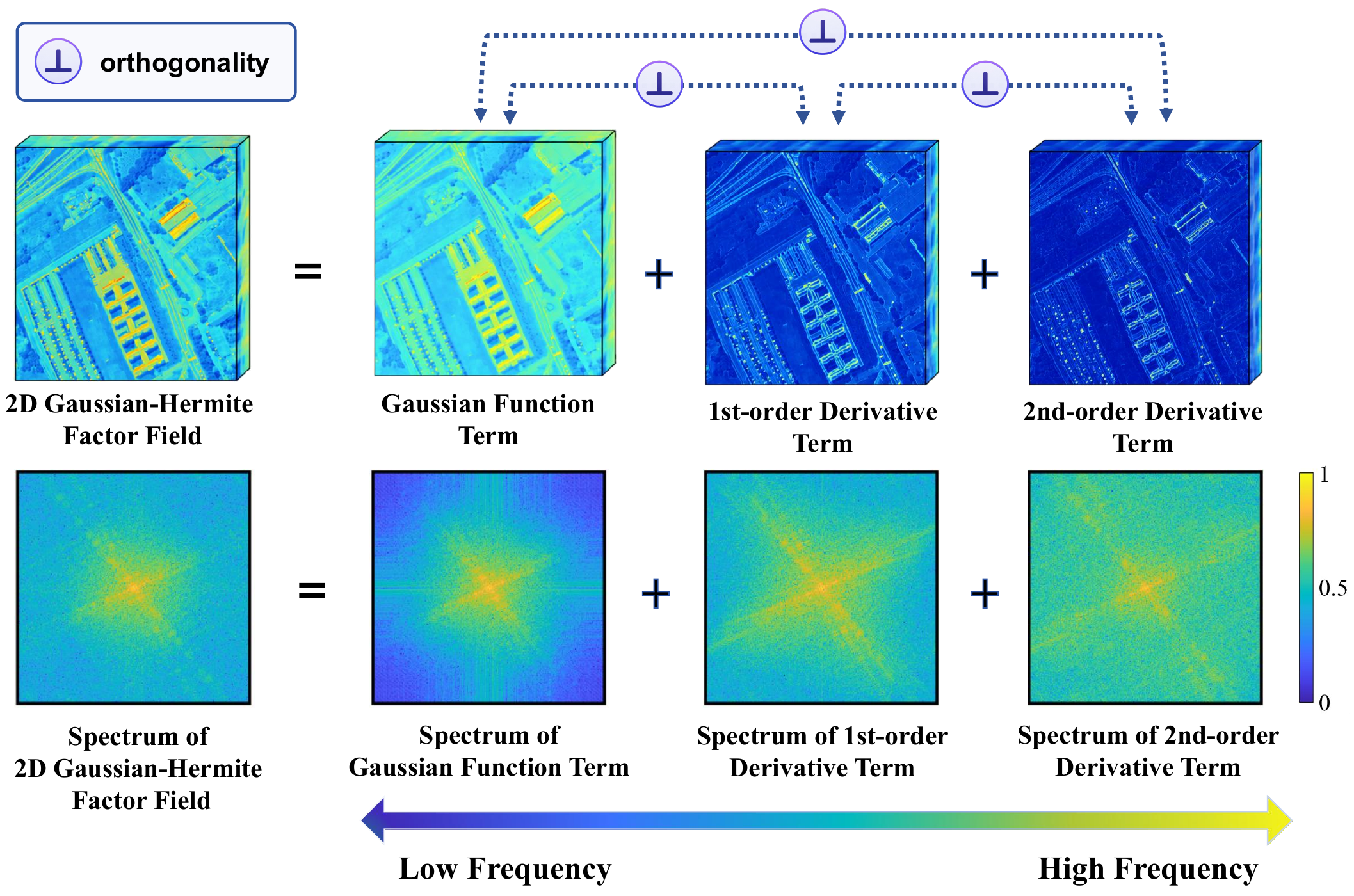}\vspace{-0.5em}
	\caption{The construction and frequency interpretation of a 2D Gaussian–Hermite factor field. The first column indicates that this field is constituted by the weighted sum of the zero-order Gaussian term and its 1st-order and 2nd-order derivative terms, and that the terms are naturally pairwise orthogonal. The second column shows the fourier spectrum images corresponding to each terms and its aggregates.}
	\label{fig:orthogonality}
	\vspace{-1em}
\end{figure}

\subsubsection{Two-Dimensional Functional Factor Field via Gaussian-Hermite Function Family}
\label{sec:spatial-gh}

The two-dimensional functional factor field $\mathcal{A}(\mathbf{p})$ describes both smooth regions and local structures on a continuous domain. We therefore construct it as a continuous aggregation of 2D Gaussian primitives enriched by directional derivatives.

Formally, let $\{G_i\}_{i=1}^{N}$ denote a set of 2D Gaussian functions, where each $G_i$ is parameterized by its center position $\boldsymbol{\mu}_i \in \mathbb{R}^2$, covariance matrix $\boldsymbol{\Sigma}_i \in \mathbb{R}^{2\times 2}$, feature vector $\mathbf{a}_i \in \mathbb{R}^{r}$. To ensure the positive semi-definite of the covariance matrix $\boldsymbol{\Sigma}_i$, the covariance is expressed via a Cholesky factorization $\boldsymbol{\Sigma}_i = \mathbf{L}_i \mathbf{L}_i^\top$ \cite{higham2009cholesky}, where $\mathbf{L}_i$ is a lower-triangular matrix whose diagonal entries, denoted by $\mathbf{l} = \{l_1, l_2, l_3\} \in \mathbb{R}^3$, are constrained to be positive by adding a small positive constant. Each 2D Gaussian function is defined as follow:\vspace{-0.3em}
\begin{equation}
	\left\{
	\begin{aligned}
		G^{0}&=G(\mathbf{p}; \boldsymbol{\mu}, \boldsymbol{\Sigma}) 
		= \exp\left( -\frac{1}{2} (\mathbf{p} - \boldsymbol{\mu})^\top 
		\boldsymbol{\Sigma}^{-1} (\mathbf{p} - \boldsymbol{\mu}) \right),\\
		G^{1}&=D_{(1,1)}G = (1,1) \cdot \nabla G\\
		&= \frac{\partial}{\partial x} G(\mathbf{p}; \boldsymbol{\mu}, \boldsymbol{\Sigma}) + \frac{\partial}{\partial y} G(\mathbf{p}; \boldsymbol{\mu}, \boldsymbol{\Sigma})\\
		&= -\Big[\big(\boldsymbol{\Sigma}^{-1}(\mathbf{p}-\boldsymbol{\mu})\big)_x +\big(\boldsymbol{\Sigma}^{-1}(\mathbf{p}-\boldsymbol{\mu})\big)_y\Big]G(\mathbf{p}; \boldsymbol{\mu}, \boldsymbol{\Sigma}),\\
		G^{2}&=\Delta G =  \frac{\partial^2}{\partial x^2} G(\mathbf{p}; \boldsymbol{\mu}, \boldsymbol{\Sigma}) + \frac{\partial^2}{\partial y^2} G(\mathbf{p}; \boldsymbol{\mu}, \boldsymbol{\Sigma})\\
		&=\left(
		(\mathbf{p}-\boldsymbol{\mu})^\top\boldsymbol{\Sigma}^{-2}(\mathbf{p}-\boldsymbol{\mu})
		- \mathrm{Tr}(\boldsymbol{\Sigma}^{-1})
		\right)G(\mathbf{p}; \boldsymbol{\mu}, \boldsymbol{\Sigma}),\\
	\end{aligned}
	\right.
	\label{2d basis}  
\end{equation}
where $\mathbf{p} = (x, y)^\top \in \mathbb{R}^2$ denotes the coordinate, $\boldsymbol{\Sigma}_i^{-1}$ determines the direction and scale of the Gaussian ellipse, $(\cdot)_x$ and $(\cdot)_y$ denote the $x$- and $y$-components, $\mathrm{Tr}(\cdot)$ denotes the trace operator.

The final two-dimensional functional factor field is then expressed as a weighted fusion of the three orders:
\begin{equation} 
	\begin{aligned}
		\mathcal{A}(\mathbf{p}) &= 
		\omega_0{\sum_{i=1}^{N}}  \mathbf{a}^{0}_{i} G^{0}_{i} + \omega_1{\sum_{i=1}^{N}} \mathbf{a}^{1}_{i} G^{1}_{i} + \omega_2{\sum_{i=1}^{N}} \mathbf{a}^{2}_{i} G^{2}_{i},
	\end{aligned}
\end{equation}
where $(\omega_0, \omega_1, \omega_2)$ are two-dimensional aggregation weights. For each Gaussian-Hermite primitive, $G_i^1$ and $G_i^2$ are derived from the same Gaussian primitive $G_i^0$, and therefore share the same center $\boldsymbol{\mu}_i$ and covariance matrix $\boldsymbol{\Sigma}_i$. This construction preserves the weighted orthogonality across different derivative orders within each Gaussian-Hermite primitive.

As illustrated in Fig.~\ref{fig:orthogonality}, $G^{0}$ mainly captures localized smooth structures, while $G^{1}$ and $G^{2}$ characterize 1-st and 2-nd order variations associated with edges, curvature, and finer details. Their Fourier spectra exhibit distinct yet complementary frequency responses, with higher-order derivatives showing stronger sensitivity to high-frequency variations, enabling the factor field to
represent structures across a broad range of frequency components.

\subsubsection{One-Dimensional Functional Factor Field via Gaussian-Hermite Function Family}
\label{sec:auxiliary coordinate-gh}

We model the one-dimensional functional factor field as a continuous field on $z\in\mathbb{R}$ by using Gaussian-Hermite primitives that encode function values, first-order and second-order derivatives. In the one-dimensional functional factor field, these components are
\begin{equation}
	\left\{
	\begin{aligned}
		&g^{0}=g(z; \mu, \sigma) = \exp\left( -\frac{(z - \mu)^2}{2\sigma^2} \right),\\
		&g^{1}=\nabla g = \frac{d}{dz} g(z; \mu, \sigma) = -\frac{(z - \mu)}{\sigma^2}g(z; \mu, \sigma),\\
		&g^{2}=\Delta g = \frac{d^2}{dz^2} g(z;\mu,\sigma) = \frac{(z - \mu)^2-\sigma^2}{\sigma^4}g(z; \mu, \sigma),\\
	\end{aligned}
	\right.
	\label{1d basis}  
\end{equation}
where  ${\mu} \in \mathbb{R}$ is center position and ${\sigma} \in \mathbb{R}^{+}$ denotes the standard deviation. Moreover, the 1D Gaussian-Hermite primitive is also defined with the feature vector $\mathbf{b} \in \mathbb{R}^{r}$, to accommodate interactions with other factor fields.

Based on the Gaussian–Hermite function family, we construct the one-dimensional functional factor field using 1D Gaussian–Hermite functions:
\begin{equation} 
	\begin{aligned}
		\mathbf{E}(z) &= 
		\kappa_0 {\sum_{j=1}^{M}}  \mathbf{b}^{0}_{j}\, g^{0}_{j}+ \kappa_1 {\sum_{j=1}^{M}}  \mathbf{b}^{1}_{j}\, g^{1}_{j}+ \kappa_2 {\sum_{j=1}^{M}}  \mathbf{b}^{2}_{j}\, g^{2}_{j},
	\end{aligned}
\end{equation}
where $(\kappa_0, \kappa_1,\kappa_2)$ are one-dimensional aggregation weights. For each Gaussian--Hermite primitive $j$, $g_j^1$ and $g_j^2$ are derived from the same Gaussian primitive $g_j^0$, and therefore share the same center $\mu_j$ and scale $\sigma_j$. Accordingly, different derivative orders within each primitive retain the weighted orthogonality.

\subsection{GHCF for Multi-Dimensional Data Processing}

\subsubsection{Hyperspectral and Multispectral Image (HSI-MSI) Fusion}
HSI-MSI fusion aims to recover a high-resolution hyperspectral image (HR-HSI)
$\mathcal{Z}\in\mathbb{R}^{H\times W\times B}$ by jointly exploiting a
low-resolution HSI (LR-HSI)
$\mathcal{X}\in\mathbb{R}^{h\times w\times B}$ and a high-resolution MSI
(HR-MSI) $\mathcal{Y}\in\mathbb{R}^{H\times W\times b}$. The observations are
typically related to $\mathcal{Z}$ through the degradation models:
\begin{equation}
	\mathcal{X} = \mathcal{D}(\mathcal{Z}) + \mathcal{N}_{\mathcal{X}}, 
\end{equation}
\begin{equation}
	\mathcal{Y} = \mathcal{Z} \times_3 \mathbf{F} + \mathcal{N}_{\mathcal{Y}},\vspace{-0.5em}
\end{equation}
where $\mathcal{D}(\cdot)$ denotes spatial degradation and $\mathbf{F}$ is the
spectral response function (SRF) matrix, $\mathcal{N}_{\mathcal{X}}$ and $\mathcal{N}_{\mathcal{Y}}$ represent Gaussian noise terms corresponding to each observation.

To cope with the high dimensionality of the spectral domain, a widely adopted strategy is to project $\mathcal{Z}$ onto a lower-dimensional subspace, enabling more compact and efficient representations. Specifically, the HR-HSI is approximated as:
\begin{equation}
	\mathcal{Z} = \mathcal{A} \times_3 \mathbf{E},\vspace{-0.5em}
\end{equation}
where $\mathcal{A} \in \mathbb{R}^{H \times W \times r}$ represents the subspace coefficient tensor capturing spatial feature, $\mathbf{E} \in \mathbb{R}^{r \times B}$ denotes the spectral basis matrix, $r$ is the number of subspace dimensions.

Under the GHCF, we can formulate the following HSI-MSI fusion model:
\begin{equation}
	\begin{aligned}
		\min _{{\theta}_{\mathcal{A}},{\theta}_{\mathbf{E}}} ~&\left\|\mathcal{D}(\mathcal{A}(\mathbf{p}) \times_3 \mathbf{E}(z))-\mathcal{X}\right\|_F^2
		+\\&{\alpha}\left\|(\mathcal{A}(\mathbf{p}) \times_3 \mathbf{E}(z)) \times_3 \mathbf{F}-\mathcal{Y}\right\|_F^2,\\
		\text{ s.t. }~
		&\mathcal{A}(\mathbf{p}) = {\sum_{u=0}^{2}} \big( \omega_u{\sum_{i=1}^{N}}  \mathbf{a}^{u}_{i} G^{u}_{i} \big),\\
		&\mathbf{E}(z) = 
		{\sum_{v=0}^{2}} \big( \kappa_v {\sum_{j=1}^{M}}  \mathbf{b}^{v}_{j}\, g^{v}_j\big),
		\label{loss_1}
	\end{aligned}
\end{equation}
where the first fidelity term enforces consistency with the spectrally rich LR-HSI, while the second term injects high-resolution spatial information from the HR-MSI. Both degraded observations are generated from the same continuous factor fields, so the recovered HR-HSI is constrained to be spatially detailed, spectrally faithful, and low-rank in the GHCF factor space.

\subsubsection{3D-Magnetic Resonance Imaging (3D-MRI) Reconstruction from K-space}
3D-MRI reconstruction aims to recover a complete volumetric image from
undersampled measurements acquired in the Fourier domain. Let
$\mathcal{O}\in\mathbb{R}^{H\times W\times C}$ denote the underlying MRI volume,
and let $\mathcal{K}$ represent its fully sampled K-space obtained by the
Fourier transform $\mathcal{FFT}(\cdot)$. Given an undersampling mask
$\mathbf{M}$, the acquired measurements are formulated as:
\begin{equation}
	\mathcal{K}_{\Omega}
	=
	\mathbf{M}\odot\mathcal{FFT}(\mathcal{O}),\vspace{-0.5em}
\end{equation}
where $\odot$ denotes the element-wise multiplication and
$\mathbf{M}$ determines the sampled Fourier coefficients. Different from
image-domain inpainting, the missing information in MRI reconstruction is
defined in the frequency domain, requiring the recovered image to satisfy
the measured K-space consistency.

In GHCF, the MRI volume is represented by a continuous field and reconstructed by sampling the learned representation on the coordinate grid:
\begin{equation}
	\begin{aligned}
		\min_{\Theta}\quad
		&
		\left\|
		\mathbf{M}\odot(\mathcal{FFT}(\mathcal{Z})-\mathcal{K}_{\Omega}\right\|_F^2,\\
		\text{s.t.}\quad
		&\mathcal{Z}=\mathcal{S}_{\Gamma}[\mathcal{A}(\mathbf{p})\times_3\mathbf{E}(z)],\\
		&\mathcal{A}(\mathbf{p}) = {\sum_{u=0}^{2}} \big( \omega_u{\sum_{i=1}^{N}}  \mathbf{a}^{u}_{i} G^{u}_{i} \big),\\
		&\mathbf{E}(z) = 
		{\sum_{v=0}^{2}} \big( \kappa_v {\sum_{j=1}^{M}}  \mathbf{b}^{v}_{j}\, g^{v}_j\big),
		\label{loss_mri}
	\end{aligned}\vspace{-0.5em}
\end{equation}
where the reconstruction is obtained by optimizing the Fourier-domain data fidelity term, and $\mathbf{p}$ and $z$ denote the coordinates. Unlike conventional compressed sensing, GHCF learns an adaptive frequency-aware continuous representation that effectively recovers missing frequency components while preserving global intensity and local anatomical details under highly incomplete K-space sampling.

\subsubsection{Multi-Dimensional Data Completion on and Beyond Meshgrids}
Multi-dimensional data completion aims to recover missing observations from partially observed data. 
Let $\Gamma$ denote the target coordinates and $\Omega$ the observed index set. 
GHCF reconstructs the data by sampling the continuous field $\mathcal{F}_{\Theta}$ at $\Gamma$:
\begin{equation}
	\begin{aligned}
		\min_{\Theta}\; ~&
		\left\|
		\mathcal{P}_{\Omega}
		\left(
		\mathcal{Z}-\mathcal{O}
		\right)
		\right\|_F^2,\\
		\mathrm{s.t.}\quad
		&\mathcal{Z}
		=
		\mathcal{S}_{\Gamma}
		[\mathcal{F}_{\Theta}]
		=
		\mathcal{S}_{\Gamma}
		[\mathcal{A}(\mathbf{p})\times_3\mathbf{E}(z)],\\
		&\mathcal{A}(\mathbf{p}) = {\sum_{u=0}^{2}} \big( \omega_u{\sum_{i=1}^{N}}  \mathbf{a}^{u}_{i} G^{u}_{i} \big),\\
		&\mathbf{E}(z) = 
		{\sum_{v=0}^{2}} \big( \kappa_v {\sum_{j=1}^{M}}  \mathbf{b}^{v}_{j}\, g^{v}_j\big),
	\end{aligned}
	\label{loss_completion}
\end{equation}
for the observed data $\mathcal{O}$ on meshgrids, $\Gamma$ corresponds to regular coordinates, where GHCF provides a frequency-aware continuous representation for recovering missing tensor entries. 

Beyond meshgrids, $\Gamma$ can directly consist of irregularly distributed coordinates. For spatial transcriptomics, the spatial coordinate $\mathbf{p}$ corresponds to an irregular tissue location, while each gene $j$ is associated with a learnable latent coordinate $\xi_j$. Accordingly, the sampling domain is represented as $\Gamma=\{(\mathbf{p}_i,\xi_j)\}$, allowing GHCF to model irregular spatial expression patterns and making it suitable for different gene indices.

\begin{table*}[thb!]
	\centering
	\caption{Quantitative comparison on three datasets. 
		(Bold: best; Underline: second best)}
	\renewcommand\arraystretch{1.25}
	\setlength{\tabcolsep}{2.2pt}
	\resizebox{\textwidth}{!}{
		\begin{tabular}{c|ccccc|ccccc|ccccc}
			\Xhline{0.8pt}
			{Dataset}
			& \multicolumn{5}{c|}{\emph{PaviaU}} 
			& \multicolumn{5}{c|}{\emph{WDC}} 
			& \multicolumn{5}{c}{\emph{Houston}} \\
			\cline{1-16}
			{Method}
			& {PSNR$\uparrow$} 
			& {SSIM$\uparrow$} 
			& {UIQI$\uparrow$} 
			& {SAM$\downarrow$} 
			& {ERGAS$\downarrow$}
			& {PSNR$\uparrow$} 
			& {SSIM$\uparrow$} 
			& {UIQI$\uparrow$} 
			& {SAM$\downarrow$} 
			& {ERGAS$\downarrow$}
			& {PSNR$\uparrow$} 
			& {SSIM$\uparrow$} 
			& {UIQI$\uparrow$} 
			& {SAM$\downarrow$} 
			& {ERGAS$\downarrow$} \\
			\hline\hline
			
			CNMF    
			& 39.549 & 0.967 & 0.995 & 0.285 & 1.816
			& 37.738 & 0.971 & 0.993 & 0.565 & 2.427
			& 42.459 & 0.981 & 0.996 & 0.251 & 3.318 \\
			
			HySure  
			& 39.767 & 0.962 & 0.996 & 0.265 & 1.741
			& 38.261 & 0.980 & 0.994 & 0.517 & 2.311
			& 40.703 & 0.982 & 0.988 & 0.268 & 3.301 \\
			
			CUCaNet 
			& 38.258 & 0.965 & 0.996 & 0.305 & 2.042
			& 37.328 & 0.986 & 0.996 & 0.563 & 2.920
			& 43.327 & 0.974 & 0.994 & 0.212 & 2.834 \\
			
			GSFus 
			& 38.944 & 0.962 & 0.996 & 0.332 & 2.045
			& 36.461 & 0.968 & 0.986 & 0.562 & 2.619
			& 39.236 & 0.944 & 0.993 & 0.293 & 2.837 \\
			
			ARGS-Diff 
			& \underline{41.413} & 0.972 & 0.997 & 0.291 & 1.668
			& \underline{39.678} & \underline{0.985} & \underline{0.995} & \underline{0.418} & \underline{2.057}
			& \underline{45.299} & \underline{0.987} & \underline{0.997} & \underline{0.157} & \underline{2.126} \\
			
			CLoRF 
			& 41.206 & \underline{0.973} & \underline{0.997} & \underline{0.278} & \underline{1.563}
			& 39.208 & 0.985 & 0.993 & 0.488 & 2.058
			& 44.570 & 0.986 & 0.996 & 0.161 & 2.257 \\
			
			GHCF
			& \textbf{42.629} & \textbf{0.979} & \textbf{0.998} & \textbf{0.249} & \textbf{1.440}
			& \textbf{41.043} & \textbf{0.986} & \textbf{0.997} & \textbf{0.410} & \textbf{1.797}
			& \textbf{46.236} & \textbf{0.988} & \textbf{0.998} & \textbf{0.149} & \textbf{1.900} \\
			
			\Xhline{0.8pt}
		\end{tabular}
	}\vspace{-1em}
	\label{Fusion}
\end{table*}

\begin{figure*}[ht!]
	\scriptsize
	\setlength{\tabcolsep}{2pt}
	\begin{center}
		\begin{tabular}{ccccccccc}
			\includegraphics[width=0.105\textwidth]{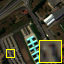}&\hspace{-1.5mm}
			\includegraphics[width=0.105\textwidth]{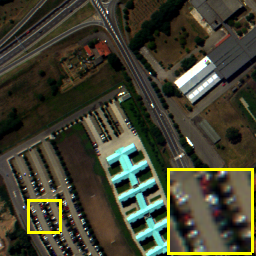}&\hspace{-1.5mm}
			\includegraphics[width=0.105\textwidth]{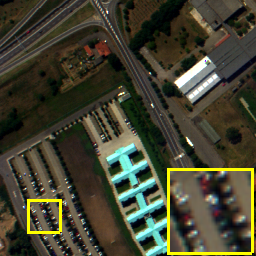}&\hspace{-1.5mm}
			\includegraphics[width=0.105\textwidth]{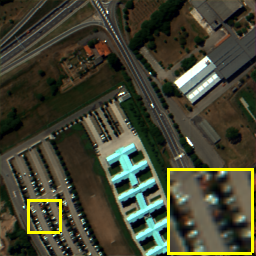}&\hspace{-1.5mm}
			\includegraphics[width=0.105\textwidth]{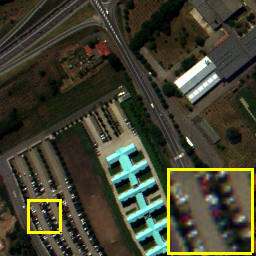}&\hspace{-1.5mm}
			\includegraphics[width=0.105\textwidth]{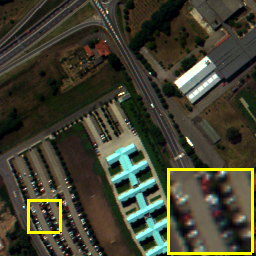}&\hspace{-1.5mm}
			\includegraphics[width=0.105\textwidth]{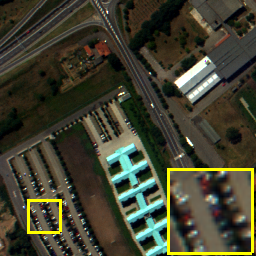}&\hspace{-1.5mm}
			\includegraphics[width=0.105\textwidth]{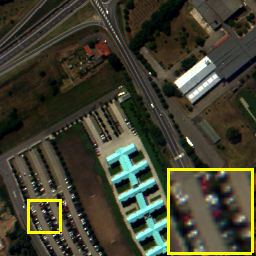}&\hspace{-1.5mm}
			\includegraphics[width=0.105\textwidth]{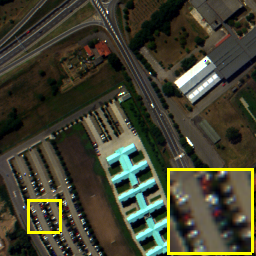}
			\\
			\includegraphics[width=0.105\textwidth]{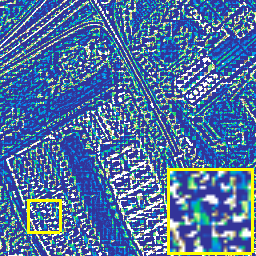}&\hspace{-1.5mm}
			\includegraphics[width=0.105\textwidth]{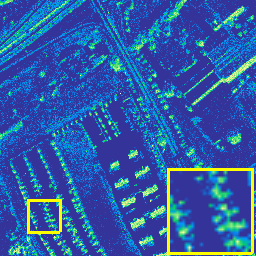}&\hspace{-1.5mm}
			\includegraphics[width=0.105\textwidth]{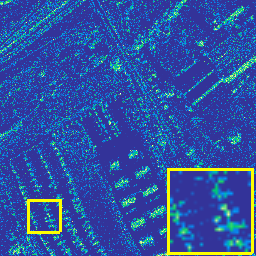}&\hspace{-1.5mm}
			\includegraphics[width=0.105\textwidth]{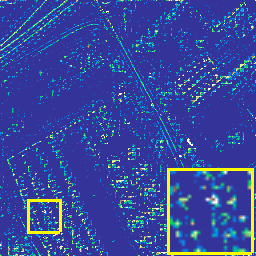}&\hspace{-1.5mm}
			\includegraphics[width=0.105\textwidth]{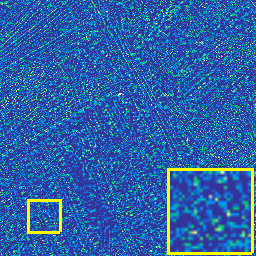}&\hspace{-1.5mm}
			\includegraphics[width=0.105\textwidth]{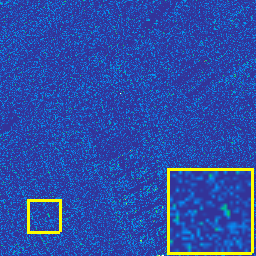}&\hspace{-1.5mm}
			\includegraphics[width=0.105\textwidth]{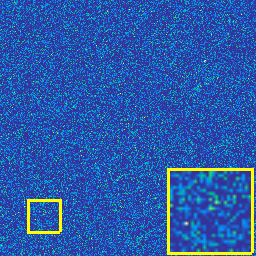}&\hspace{-1.5mm}
			\includegraphics[width=0.105\textwidth]{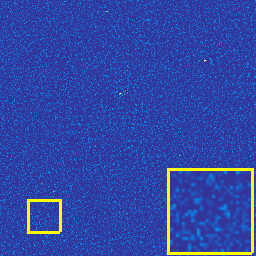}&\hspace{-1.5mm}
			\includegraphics[width=0.105\textwidth]{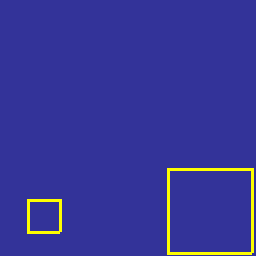}
			\\
			\includegraphics[width=0.105\textwidth]{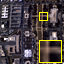}&\hspace{-1.5mm}
			\includegraphics[width=0.105\textwidth]{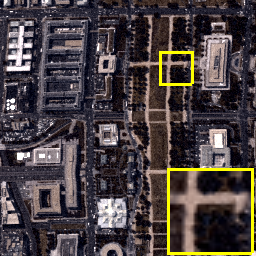}&\hspace{-1.5mm}
			\includegraphics[width=0.105\textwidth]{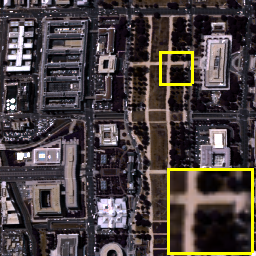}&\hspace{-1.5mm}
			\includegraphics[width=0.105\textwidth]{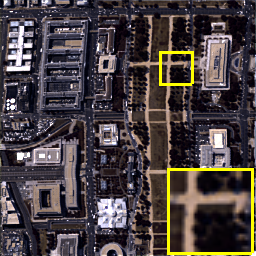}&\hspace{-1.5mm}
			\includegraphics[width=0.105\textwidth]{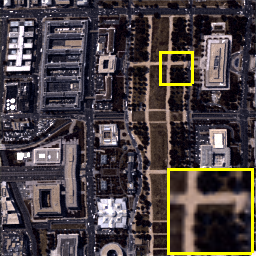}&\hspace{-1.5mm}
			\includegraphics[width=0.105\textwidth]{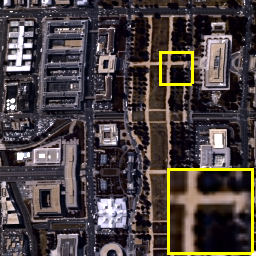}&\hspace{-1.5mm}
			\includegraphics[width=0.105\textwidth]{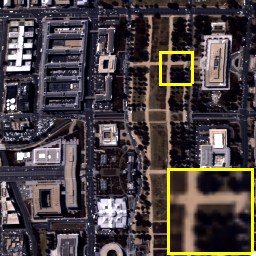}&\hspace{-1.5mm}
			\includegraphics[width=0.105\textwidth]{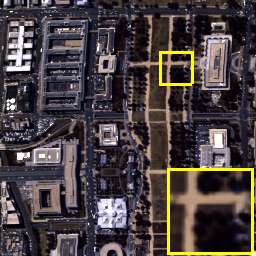}&\hspace{-1.5mm}
			\includegraphics[width=0.105\textwidth]{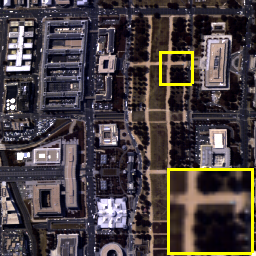}
			\\
			\includegraphics[width=0.105\textwidth]{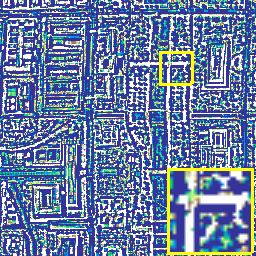}&\hspace{-1.5mm}
			\includegraphics[width=0.105\textwidth]{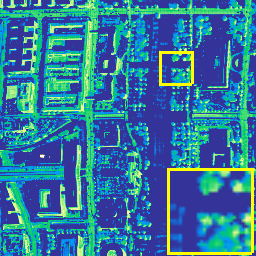}&\hspace{-1.5mm}
			\includegraphics[width=0.105\textwidth]{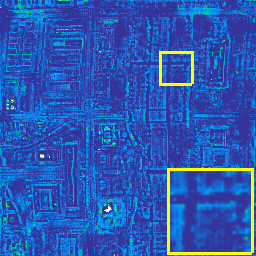}&\hspace{-1.5mm}
			\includegraphics[width=0.105\textwidth]{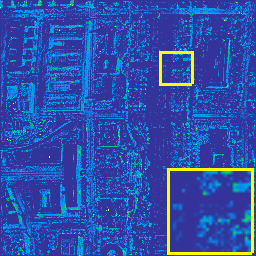}&\hspace{-1.5mm}
			\includegraphics[width=0.105\textwidth]{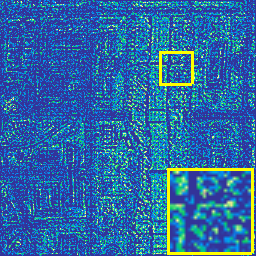}&\hspace{-1.5mm}
			\includegraphics[width=0.105\textwidth]{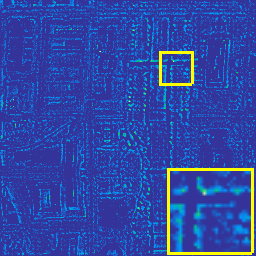}&\hspace{-1.5mm}
			\includegraphics[width=0.105\textwidth]{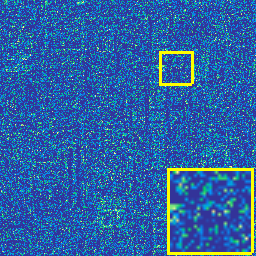}&\hspace{-1.5mm}
			\includegraphics[width=0.105\textwidth]{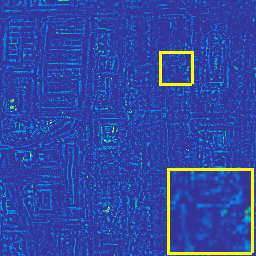}&\hspace{-1.5mm}
			\includegraphics[width=0.105\textwidth]{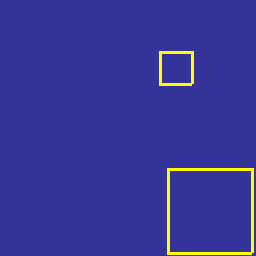}
			\\
			\includegraphics[width=0.105\textwidth]{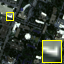}&\hspace{-1.5mm}
			\includegraphics[width=0.105\textwidth]{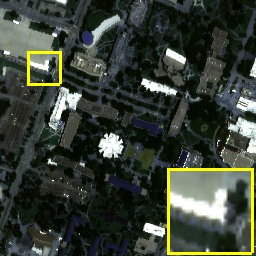}&\hspace{-1.5mm}
			\includegraphics[width=0.105\textwidth]{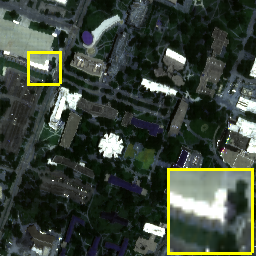}&\hspace{-1.5mm}
			\includegraphics[width=0.105\textwidth]{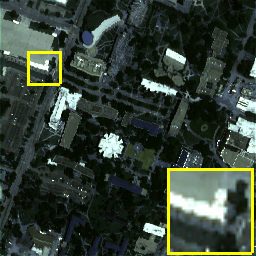}&\hspace{-1.5mm}
			\includegraphics[width=0.105\textwidth]{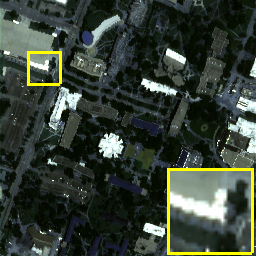}&\hspace{-1.5mm}
			\includegraphics[width=0.105\textwidth]{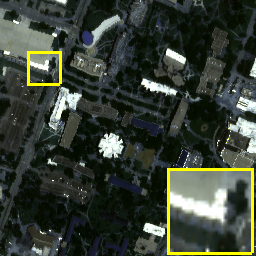}&\hspace{-1.5mm}
			\includegraphics[width=0.105\textwidth]{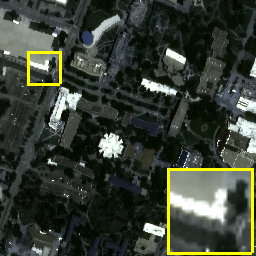}&\hspace{-1.5mm}
			\includegraphics[width=0.105\textwidth]{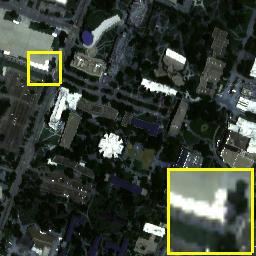}&\hspace{-1.5mm}
			\includegraphics[width=0.105\textwidth]{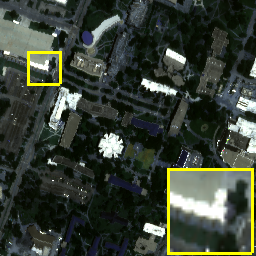}
			\\
			\includegraphics[width=0.105\textwidth]{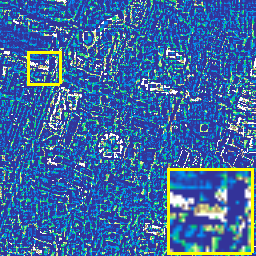}&\hspace{-1.5mm}
			\includegraphics[width=0.105\textwidth]{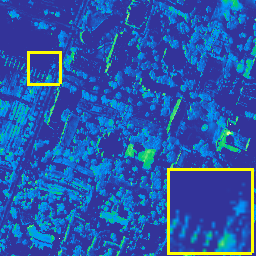}&\hspace{-1.5mm}
			\includegraphics[width=0.105\textwidth]{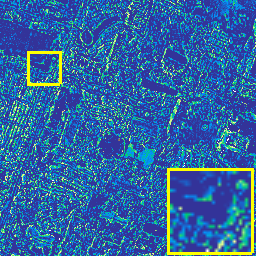}&\hspace{-1.5mm}
			\includegraphics[width=0.105\textwidth]{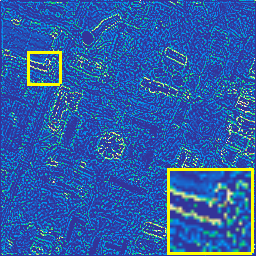}&\hspace{-1.5mm}
			\includegraphics[width=0.105\textwidth]{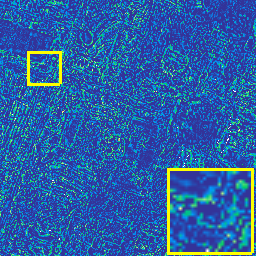}&\hspace{-1.5mm}
			\includegraphics[width=0.105\textwidth]{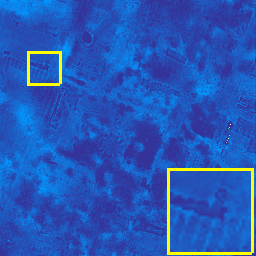}&\hspace{-1.5mm}
			\includegraphics[width=0.105\textwidth]{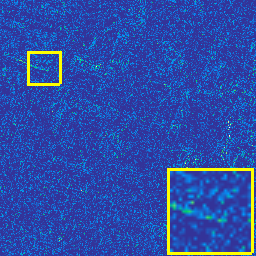}&\hspace{-1.5mm}
			\includegraphics[width=0.105\textwidth]{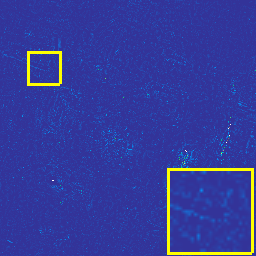}&\hspace{-1.5mm}
			\includegraphics[width=0.105\textwidth]{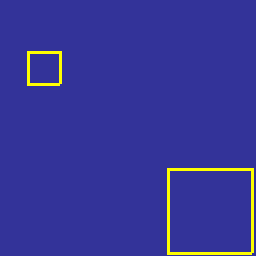}
			\\

			{LR-HSI} & {CNMF} & {HySure}  & {CUCaNet}  & {GSFus}  & {ARGS-Diff}  & {CLoRF}  & {GHCF}  &{GT}
		\end{tabular}
		\includegraphics[width=0.95\textwidth]{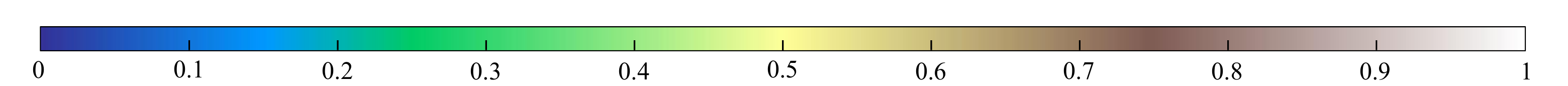}
		{\caption{Experimental results from various HSI-MSI fusion methods of HSIs \emph{PaviaU}, \emph{WDC} and \emph{Houston}. Odd rows are images composed of bands (R:51, G:30, B:8) and even rows are residual images composed of all bands averaged.}
			\label{fig: Fusion}}
	\end{center}
	\vspace{-1.8em}
\end{figure*}
\section{NUMERICAL EXPERIMENTS} \label{sec_exp}
We conduct extensive experiments to comprehensively evaluate the effectiveness and versatility of the proposed GHCF for multi-dimensional data processing\footnote{Additional experimental results are provided in supplementary material.}. Different tasks are evaluated using appropriate quantitative metrics. Specifically, peak signal-to-noise ratio (PSNR), structural similarity index measure (SSIM), and feature similarity index (FSIM) are employed for reconstruction and completion tasks, while universal image quality index (UIQI), spectral angle mapper (SAM), and relative dimensionless global error in synthesis (ERGAS) are additionally used for HSI-MSI fusion. Mean squared error (MSE) and mean Tweedie deviance (MTD) are used for spatial transcriptomics completion. All experiments are conducted using Python 3.11 with PyTorch 2.11.0 and CUDA 12.8, using an Intel Core i7-12700 CPU with 32-GB RAM and an NVIDIA RTX 4060 Ti GPU with 16-GB RAM.

The hyperparameter settings are summarized as follows. For the number of components $M$ in the 1D Gaussian-Hermite factor field, we search over $[100, 1000]$ with a step size of 100. For the number of components $N$ in the 2D Gaussian-Hermite factor field, we search over $[10^4, 10^5]$ with a step size of $10^4$. The weights $\{\omega_u\}_{u=0}^2$ and $\{\kappa_v\}_{v=0}^2$ of the various components of the Gaussian-Hermite function are chosen from the candidate set $\{0.001, 0.01, 0.1, 1, 10, 100, 1000 \}$. The other attributes of Gaussian-Hermite function in any dimension are all randomly initialized. The latent rank $r$ is selected from $[3, 180]$ according to the specific multi-dimensional data. The learning rate can be selected within the range $[10^{-2}, 10^{-4}]$.

\begin{table*}[ht!]
	\centering
	\footnotesize
	\setlength{\tabcolsep}{5pt}
	\renewcommand\arraystretch{1.15}
	
	\caption{Quantitative evaluation results of 3D-MRI reconstruction from k-space under different sampling rates (SRs). Best results are in bold and second-best are underlined.}
	
	\label{tab:mri_recon}
	
	\newcommand{\srsep}{\hspace{2pt}}
	
	\resizebox{\textwidth}{!}{
		\begin{tabular}{>{\centering\arraybackslash}p{2cm} c ccc c ccc c ccc c ccc}
			
			\Xhline{0.8pt}
			
			\multirow{2}{*}{Data} &
			\multirow{2}{*}{Method} &
			\multicolumn{3}{c}{SR=20\%} & \srsep &
			\multicolumn{3}{c}{SR=30\%} & \srsep &
			\multicolumn{3}{c}{SR=50\%} & \srsep &
			\multicolumn{3}{c}{SR=70\%} \\
			
			\cline{3-5}\cline{7-9}\cline{11-13}\cline{15-17}
			
			& &
			PSNR & SSIM & SAM & &
			PSNR & SSIM & SAM & &
			PSNR & SSIM & SAM & &
			PSNR & SSIM & SAM \\
			
			\hline\hline
			
			\multirow{7}{*}{\makecell[c]{\emph{T1}\\ (181$\times$217$\times$181)}}
			& Zero-Filled
			& 20.46 & 0.557 & 0.404
			& & 25.28 & 0.729 & 0.299
			& & 31.18 & 0.839 & 0.241
			& & 35.01 & 0.907 & 0.200 \\
			
			& TNN
			& 20.92 & 0.556 & 0.405
			& & 25.99 & 0.719 & 0.291
			& & 31.82 & 0.838 & 0.241
			& & 35.43 & 0.907 & 0.200 \\
			
			& SparseMRI
			& 21.26 & 0.561 & 0.401
			& & 26.29 & 0.729 & 0.295
			& & 31.27 & 0.834 & 0.237
			& & 36.37 & 0.908 & 0.194 \\
			
			& LORAKS
			& 21.49 & 0.562 & 0.402
			& & 26.33 & \underline{0.733} & 0.298
			& & 31.26 & 0.843 & 0.239
			& & 36.09 & 0.910 & 0.198 \\
			
			& TCTV
			& 21.15 & 0.539 & 0.410
			& & 26.88 & 0.716 & 0.303
			& & 32.75 & 0.834 & 0.243
			& & 36.40 & 0.915 & 0.192 \\
			
			& LRTFR
			& \underline{22.37} & \underline{0.598} & \underline{0.374}
			& & \underline{27.13} & 0.721 & \underline{0.250}
			& & \underline{33.07} & \underline{0.864} & \underline{0.201}
			& & \underline{36.88} & \underline{0.923} & \underline{0.182} \\
			
			& GHCF
			& \textbf{23.37} & \textbf{0.668} & \textbf{0.221}
			& & \textbf{28.86} & \textbf{0.824} & \textbf{0.155}
			& & \textbf{35.73} & \textbf{0.939} & \textbf{0.111}
			& & \textbf{38.99} & \textbf{0.967} & \textbf{0.095} \\
			
			\hline
			
			\multirow{7}{*}{\makecell[c]{\emph{T2}\\ (181$\times$217$\times$181)}}
			& Zero-Filled
			& 16.90 & 0.452 & 0.422
			& & 18.07 & 0.516 & 0.382
			& & 23.25 & 0.689 & 0.289
			& & 26.96 & 0.804 & 0.223 \\
			
			& TNN
			& 17.75 & 0.454 & 0.423
			& & 18.55 & 0.513 & 0.381
			& & 24.06 & 0.705 & 0.241
			& & 27.61 & 0.805 & 0.221 \\
			
			& SparseMRI
			& 17.87 & 0.455 & 0.421
			& & 19.03 & 0.518 & 0.381
			& & 24.30 & 0.705 & 0.242
			& & 28.19 & 0.813 & 0.216 \\
			
			& LORAKS
			& \underline{17.93} & \underline{0.456} & 0.420
			& & 19.09 & 0.520 & 0.381
			& & 24.31 & 0.704 & 0.247
			& & 28.06 & 0.809 & 0.211 \\
			
			& TCTV
			& 17.67 & 0.437 & 0.419
			& & 18.80 & 0.502 & 0.389
			& & 25.93 & 0.728 & 0.225
			& & 29.47 & 0.875 & 0.168 \\
			
			& LRTFR
			& 17.86 & 0.447 & \underline{0.402}
			& & \underline{20.03} & \underline{0.591} & \underline{0.323}
			& & \underline{26.23} & \underline{0.786} & \underline{0.189}
			& & \underline{30.95} & \underline{0.901} & \underline{0.143} \\
			
			& GHCF
			& \textbf{19.98} & \textbf{0.628} & \textbf{0.234}
			& & \textbf{22.16} & \textbf{0.704} & \textbf{0.196}
			& & \textbf{29.35} & \textbf{0.890} & \textbf{0.119}
			& & \textbf{33.99} & \textbf{0.958} & \textbf{0.085} \\
			
			\Xhline{0.8pt}
			
		\end{tabular}
	}\label{MRI}\vspace{-1em}
\end{table*}

\vspace{-0.5em}
\subsection{Image Fusion Results}
HSI-MSI fusion is a typical super-resolution task that requires going beyond the fixed discrete grid. To verify the superiority of GHCF for HSI-MSI fusion, we compare it with three model-based methods (CNMF~\cite{yokoya2011coupled}, HySure~\cite{simoes2014convex}, and GSFus~\cite{fu2021fusion}), two deep learning-based methods (CUCaNet~\cite{yao2020cross} and ARGS-Diff~\cite{zhu2025self}), and a recently developed INR-based method CLoRF~\cite{wang2025hyperspectral}. The experiments are conducted on three widely used HSI benchmark datasets\footnote{[Online]. Available: http://sipi.usc.edu/database/database.php/}, including \emph{PaviaU} (256$\times$256$\times$103), \emph{WDC} (256$\times$256$\times$191), and \emph{Houston} (256$\times$256$\times$144). For each dataset, the LR-HSI is generated by bicubic downsampling with a scale factor of 4, whereas the HR-MSI is synthesized by applying a simulated spectral response function to the HR-HSI along the spectral dimension.

Table~\ref{Fusion} shows that GHCF consistently achieves superior performance across the three benchmark datasets, demonstrating its effectiveness in recovering high-quality HR-HSI from complementary LR-HSI and HR-MSI observations. Compared with model-based and deep learning-based methods, GHCF provides better spatial reconstruction and spectral fidelity without external training data. The visual results in Fig.~\ref{fig: Fusion} further show clearer boundaries, finer textures, and lower reconstruction errors, particularly in high-frequency regions. These advantages stem from the Gaussian-Hermite representation, in which Gaussian primitives characterize smooth variations while derivative components enhance sensitivity to spatial–spectral transitions.

\begin{figure*}[ht!]
	\scriptsize
	\setlength{\tabcolsep}{2pt}
	\begin{center}
		\begin{tabular}{ccccccccc}
			\includegraphics[width=0.107\textwidth]{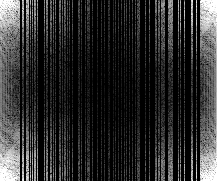}&\hspace{-1.5mm}
			\includegraphics[width=0.107\textwidth]{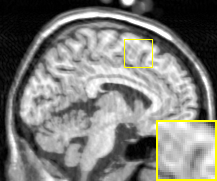}&\hspace{-1.5mm}
			\includegraphics[width=0.107\textwidth]{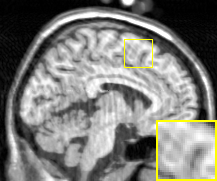}&\hspace{-1.5mm}
			\includegraphics[width=0.107\textwidth]{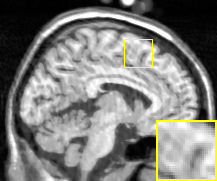}&\hspace{-1.5mm}
			\includegraphics[width=0.107\textwidth]{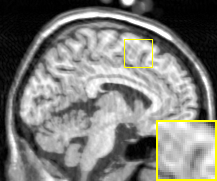}&\hspace{-1.5mm}
			\includegraphics[width=0.107\textwidth]{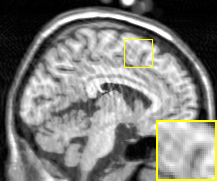}&\hspace{-1.5mm}
			\includegraphics[width=0.107\textwidth]{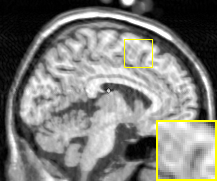}&\hspace{-1.5mm}
			\includegraphics[width=0.107\textwidth]{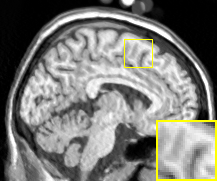}&\hspace{-1.5mm}
			\includegraphics[width=0.107\textwidth]{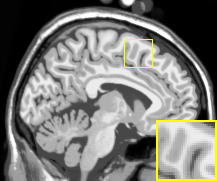}
			\\
			{K-space} &{PSNR: 31.18 dB} & {PSNR: 31.27 dB} & {PSNR: 31.26 dB}  & {PSNR: 31.26 dB}  & {PSNR: 32.75 dB}  & {PSNR: 33.07 dB}  & {PSNR: 35.73 dB} &{PSNR: Inf dB}\\
			
			\includegraphics[width=0.107\textwidth]{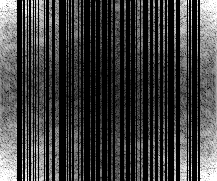}&\hspace{-1.5mm}
			\includegraphics[width=0.107\textwidth]{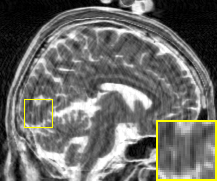}&\hspace{-1.5mm}
			\includegraphics[width=0.107\textwidth]{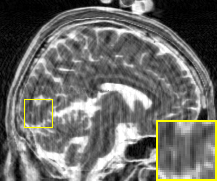}&\hspace{-1.5mm}
			\includegraphics[width=0.107\textwidth]{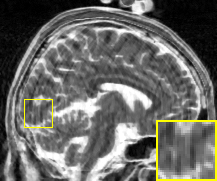}&\hspace{-1.5mm}
			\includegraphics[width=0.107\textwidth]{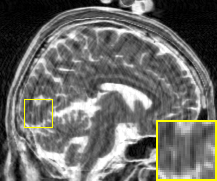}&\hspace{-1.5mm}
			\includegraphics[width=0.107\textwidth]{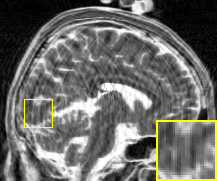}&\hspace{-1.5mm}
			\includegraphics[width=0.107\textwidth]{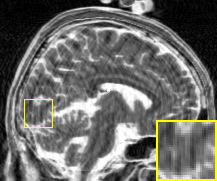}&\hspace{-1.5mm}
			\includegraphics[width=0.107\textwidth]{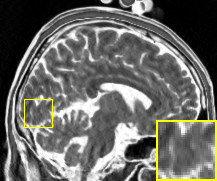}&\hspace{-1.5mm}
			\includegraphics[width=0.107\textwidth]{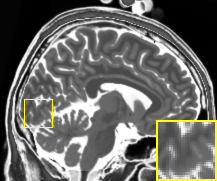}
			\\
			{K-space} &{PSNR: 23.25 dB} & {PSNR: 24.06 dB} & {PSNR: 24.30 dB}  & {PSNR: 24.31 dB}  & {PSNR: 25.93 dB}  & {PSNR: 26.23 dB}  & {PSNR: 29.35 dB} &{PSNR: Inf dB}\\

			{Observed} &{Zero-Filled} & {TNN}  & {SparseMRI}  & {LORAKS} & {TCTV}  & {LRTFR}  & {GHCF} &{GT}
		\end{tabular}
		{\caption{Experimental results from various MRI reconstruction methods of 3D-MRIs \emph{T1} and \emph{T2} (SR = 0.5, Slice: 85).}
			\label{fig: MRI}}
	\end{center}
	\vspace{-2em}
\end{figure*}

\vspace{-1em}
\subsection{3D-MRI Reconstruction Results}

3D-MRI\footnote{[Online]. Available:\\ http://brainweb.bic.mni.mcgill.ca/brainweb/selection\_normal.html/} reconstruction aims to recover a volumetric image from undersampled K-space measurements. Unlike entrywise inpainting in the image domain, the missing observations
here are frequency coefficients, so errors in their estimation may produce spatially distributed aliasing and obscure fine anatomical structures. We evaluate GHCF on \emph{T1} and \emph{T2} weighted volumes of size 181$\times$217$\times$181 at sampling rates of 20\%, 30\%, 50\%, and 70\%. The comparison includes the zero-filled reconstruction~\cite{bernstein2001effect}, the compressed-sensing method SparseMRI~\cite{lustig2007sparse}, the low-rank tensor-based methods TNN~\cite{zhang2014novel}, LORAKS~\cite{haldar2013low}, and TCTV~\cite{wang2023guaranteed}, and the INR-based method LRTFR~\cite{luo2023low}. The same predefined k-space sampling masks are used to generate the observations for all methods.

Fig.~\ref{fig: MRI} and Table~\ref{MRI} present the qualitative and quantitative results of 3D-MRI reconstruction. GHCF consistently achieves the best PSNR, SSIM, and SAM across different sampling rates for both \emph{T1} and \emph{T2} data, while producing cleaner slices with fewer aliasing artifacts and better-preserved tissue structures. The improvements can be attributed to the frequency-aware Gaussian-Hermite representation: Gaussian components characterize smooth low-frequency variations, whereas derivative components capture high-frequency transitions and fine structural details. By integrating these complementary components, GHCF effectively recovers missing frequency information and preserves inter-slice structural consistency under incomplete K-space sampling, demonstrating robust reconstruction performance across different undersampling conditions.

\begin{table*}[ht!] 
	\centering
	\footnotesize
	\setlength{\tabcolsep}{5pt}
	\renewcommand\arraystretch{1.11}
	\caption{Quantitative evaluation results of multi-dimensional data recovery based on different methods under different sampling rates (SRs). The \textbf{best} results are in bold and the \underline{second-best} results are underlined.}
	\scalebox{1.}{
		\newcommand{\srsep}{\hspace{1pt}}
		\begin{tabular}{>{\centering\arraybackslash}p{2cm} c ccc c ccc c ccc c ccc}
			\Xhline{0.8pt}
			\multirow{3}{*}{\makecell[c]{Dataset}} &
			\multirow{3}{*}{Method} &
			\multicolumn{3}{c}{SR=1$\%$} & \srsep &
			\multicolumn{3}{c}{SR=2$\%$} & \srsep &
			\multicolumn{3}{c}{SR=5$\%$} & \srsep &
			\multicolumn{3}{c}{SR=10$\%$} \\
			
			\cline{3-5}\cline{7-9}\cline{11-13}\cline{15-17}
			& &
			PSNR & SSIM & FSIM & &
			PSNR & SSIM & FSIM & &
			PSNR & SSIM & FSIM & &
			PSNR & SSIM & FSIM \\
			
			\hline \hline
			
			\multirow{7}{*}{\makecell[c]{Color images\\ \emph{House}\\ \emph{Peppers}\\ \emph{Plane} \\ (512 $\times$ 512 $\times$ 3) }}
			& Observed
			& 3.94 & 0.010 & 0.447 &
			& 3.98 & 0.012 & 0.453 &
			& 4.12 & 0.016 & 0.490 &
			& 4.34 & 0.022 & 0.511 \\
			
			& TNN
			& 14.43 & 0.201 & 0.637 &
			& 15.82 & 0.285 & 0.686 &
			& 17.31 & 0.394 & 0.749 &
			& 20.27 & 0.494 & 0.824 \\
			
			& UTNN
			& 14.38 & 0.202 & 0.635 &
			& 15.75 & 0.284 & 0.689 &
			& 17.45 & 0.400 & 0.755 &
			& 20.46 & 0.510 & 0.825 \\
			
			& TCTV
			& \underline{18.11} & \underline{0.419} & \underline{0.692} &
			& \underline{20.44} & \underline{0.511} & \underline{0.755} &
			& \underline{22.34} & 0.583 & 0.823 &
			& \underline{24.02} & \underline{0.667} & \underline{0.873} \\
			
			& HLRTF
			& 15.04 & 0.230 & 0.617 &
			& 16.12 & 0.221 & 0.666 &
			& 19.50 & 0.372 & 0.766 &
			& 22.95 & 0.558 & 0.854 \\
			
			& LRTFR
			& 17.50 & 0.382 & 0.643 &
			& 19.53 & 0.413 & 0.731 &
			& 22.05 & \underline{0.599} & \underline{0.826} &
			& 23.68 & 0.587 & 0.858 \\
			
			& GHCF
			& \textbf{18.61} & \textbf{0.427} & \textbf{0.734} &
			& \textbf{21.14} & \textbf{0.568} & \textbf{0.812} &
			& \textbf{23.80} & \textbf{0.679} & \textbf{0.882} &
			& \textbf{25.96} & \textbf{0.756} & \textbf{0.923} \\
			
			\cline{1-17}
			
			\multirow{7}{*}{\makecell[c]{MSIs\\ \emph{Feathers}\\ \emph{Flowers}\\ \emph{Toy} \\ (256 $\times$ 256 $\times$ 31) }}
			& Observed
			& 13.81 & 0.247 & 0.647 &
			& 13.85 & 0.255 & 0.641 &
			& 13.99 & 0.458 & 0.643 &
			& 14.22 & 0.315 & 0.658 \\
			
			& TNN
			& 24.14 & 0.685 & 0.798 &
			& 26.51 & 0.781 & 0.855 &
			& 29.74 & 0.864 & 0.908 &
			& 33.09 & 0.912 & 0.942 \\
			
			& UTNN
			& 24.29 & 0.691 & 0.803 &
			& 26.77 & 0.789 & 0.861 &
			& 30.30 & 0.879 & 0.917 &
			& 34.24 & 0.933 & 0.954 \\
			
			& TCTV
			& 24.67 & \underline{0.715} & 0.804 &
			& 28.29 & 0.810 & 0.855 &
			& 32.40 & 0.906 & 0.934 &
			& 37.03 & 0.961 & 0.966 \\
			
			& HLRTF
			& 24.65 & 0.672 & 0.801 &
			& 28.01 & 0.780 & 0.852 &
			& \underline{34.40} & \underline{0.930} & \underline{0.957} &
			& 37.69 & \underline{0.971} & \underline{0.979} \\
			
			& LRTFR
			& \underline{26.15} & 0.692 & \underline{0.807} &
			& \underline{30.11} & \underline{0.829} & \underline{0.874} &
			& 33.52 & 0.922 & 0.938 &
			& \underline{38.50} & 0.975 & 0.977 \\
			
			& GHCF
			& \textbf{28.86} & \textbf{0.821} & \textbf{0.873} &
			& \textbf{31.31} & \textbf{0.867} & \textbf{0.898} &
			& \textbf{36.75} & \textbf{0.951} & \textbf{0.963} &
			& \textbf{41.34} & \textbf{0.982} & \textbf{0.985} \\
			
			\cline{1-17}
			
			\multirow{7}{*}{\makecell[c]{Videos\\ \emph{Akiyo}\\ \emph{Container}\\ \emph{News}\\ (144 $\times$ 176 $\times$ 50)  }}
			& Observed
			& 6.74 & 0.004 & 0.460 &
			& 6.78 & 0.007 & 0.441 &
			& 6.92 & 0.014 & 0.438 &
			& 7.15 & 0.024 & 0.447 \\
			
			& TNN
			& 22.43 & 0.640 & 0.788 &
			& 24.26 & 0.768 & 0.867 &
			& 27.31 & 0.873 & 0.887 &
			& 30.43 & 0.896 & 0.953 \\
			
			& UTNN
			& 22.57 & 0.648 & 0.792 &
			& 24.44 & 0.773 & 0.869 &
			& 27.62 & 0.874 & 0.890 &
			& 30.85 & 0.899 & 0.956 \\
			
			& TCTV
			& 22.63 & 0.614 & 0.762 &
			& 24.57 & 0.739 & 0.848 &
			& \underline{28.23} & 0.866 & 0.921 &
			& 31.00 & 0.918 & 0.953 \\
			
			& HLRTF
			& 23.46 & \underline{0.698} & 0.818 &
			& 25.43 & \underline{0.793} & 0.872 &
			& 28.12 & \underline{0.879} & 0.911 &
			& \underline{31.36} & \underline{0.932} & \underline{0.964} \\
			
			& LRTFR
			& \underline{23.69} & 0.693 & \underline{0.833} &
			& \underline{25.55} & 0.783 & \underline{0.886} &
			& 28.10 & 0.869 & \underline{0.927} &
			& 30.78 & 0.913 & 0.924 \\
			
			& GHCF
			& \textbf{24.63} & \textbf{0.761} & \textbf{0.875} &
			& \textbf{26.70} & \textbf{0.836} & \textbf{0.908} &
			& \textbf{29.85} & \textbf{0.908} & \textbf{0.946} &
			& \textbf{32.55} & \textbf{0.946} & \textbf{0.966} \\
			
			\Xhline{0.8pt}
		\end{tabular}
		\label{Inpainting}
		
	}\vspace{-1em}
\end{table*}

\begin{figure*}[ht!]
	\scriptsize
	\setlength{\tabcolsep}{2pt}
	\begin{center}
		\begin{tabular}{ccccccccc}
			\includegraphics[width=0.115\textwidth]{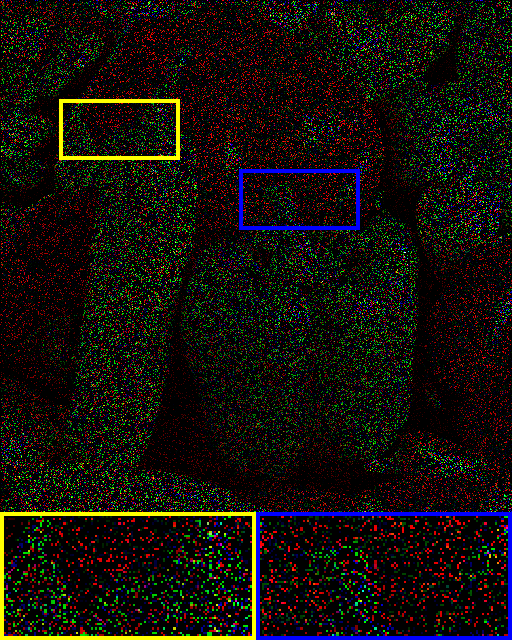}&\hspace{-1.5mm}
			\includegraphics[width=0.115\textwidth]{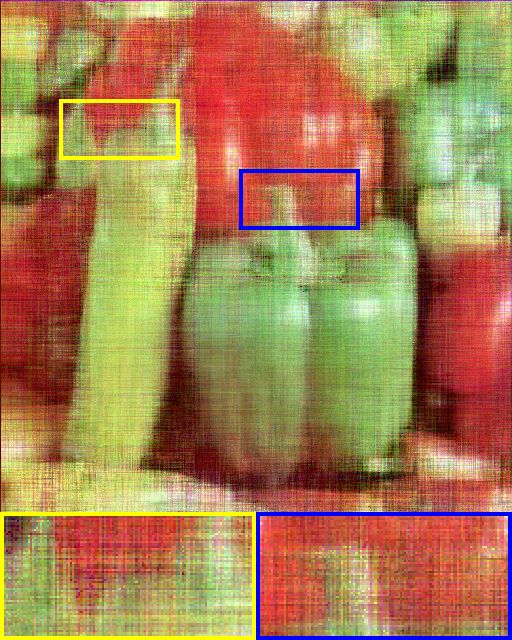}&\hspace{-1.5mm}
			\includegraphics[width=0.115\textwidth]{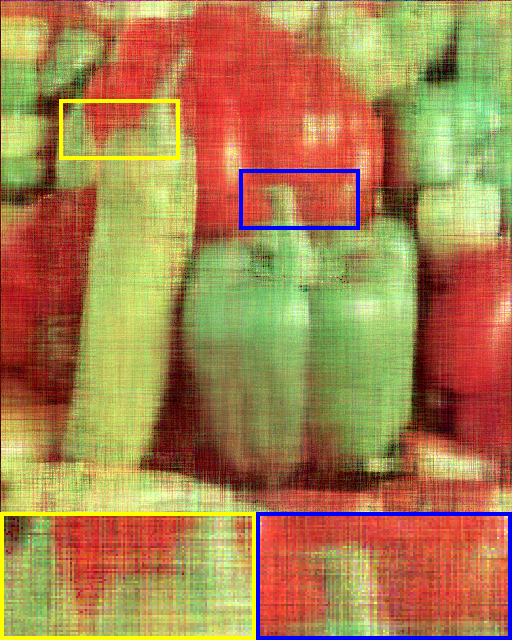}&\hspace{-1.5mm}
			\includegraphics[width=0.115\textwidth]{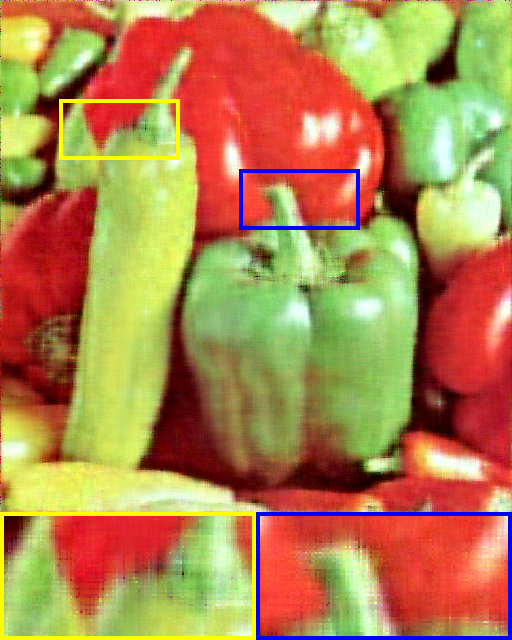}&\hspace{-1.5mm}
			\includegraphics[width=0.115\textwidth]{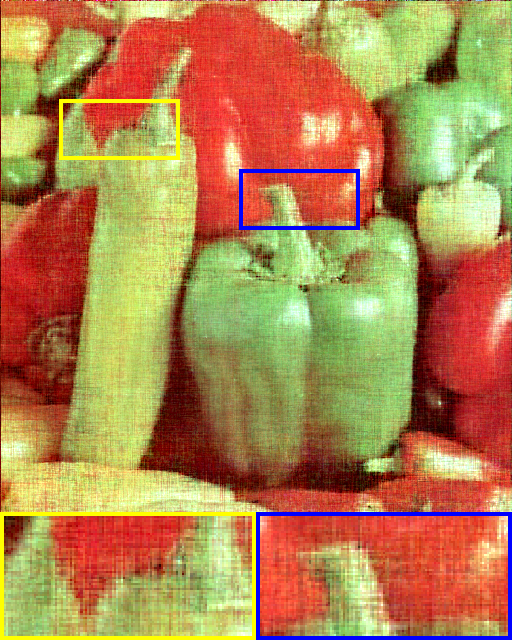}&\hspace{-1.5mm}
			\includegraphics[width=0.115\textwidth]{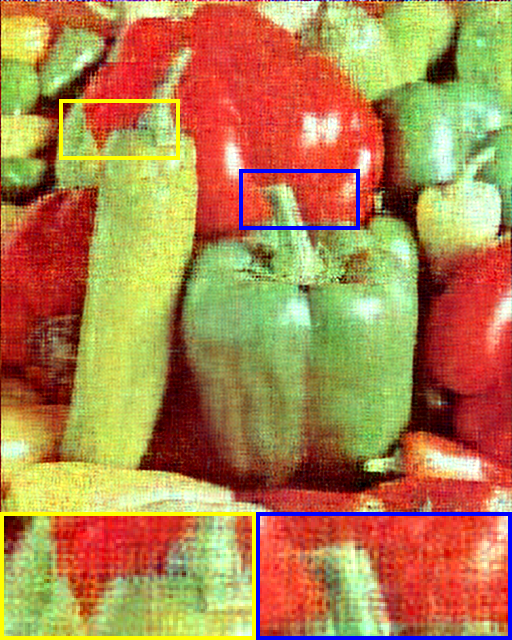}&\hspace{-1.5mm}
			\includegraphics[width=0.115\textwidth]{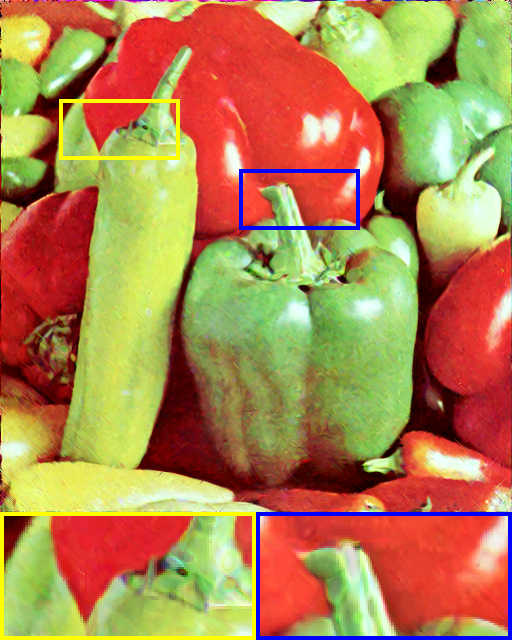}&\hspace{-1.5mm}
			\includegraphics[width=0.115\textwidth]{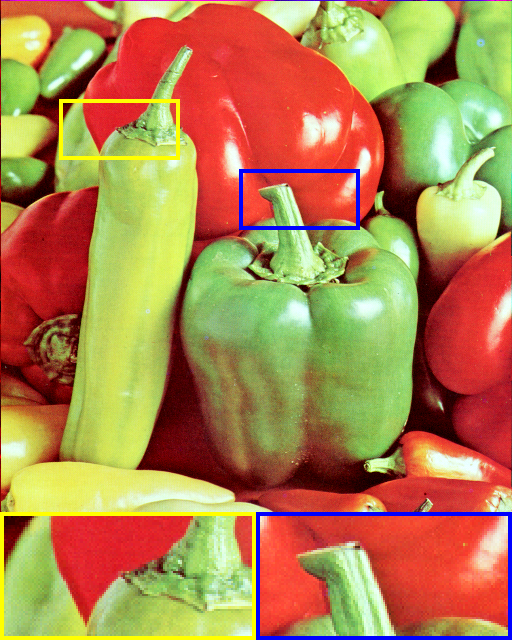}
			\\
			{PSNR: 6.34 dB} & {PSNR: 18.62 dB} & {PSNR: 18.80 dB}  & {PSNR: 24.40 dB}  & {PSNR: 21.91 dB}  & {PSNR: 23.57 dB}  & {PSNR: 26.31 dB} &{PSNR: Inf dB}\\
			
			\includegraphics[width=0.115\textwidth]{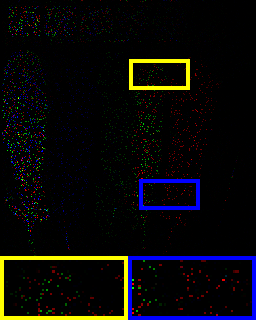}&\hspace{-1.5mm}
			\includegraphics[width=0.115\textwidth]{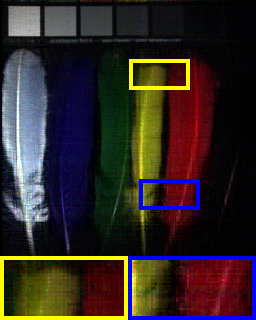}&\hspace{-1.5mm}
			\includegraphics[width=0.115\textwidth]{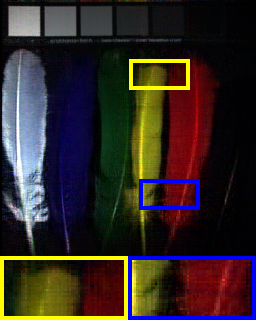}&\hspace{-1.5mm}
			\includegraphics[width=0.115\textwidth]{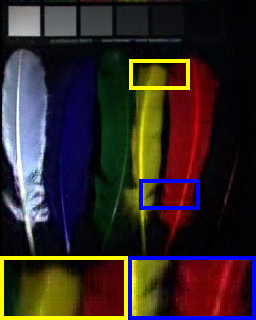}&\hspace{-1.5mm}
			\includegraphics[width=0.115\textwidth]{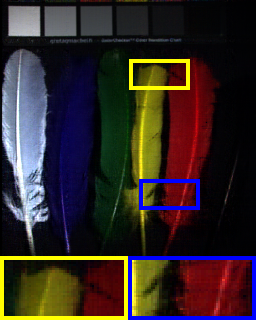}&\hspace{-1.5mm}
			\includegraphics[width=0.115\textwidth]{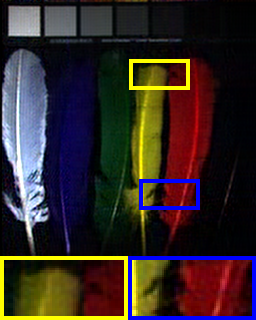}&\hspace{-1.5mm}
			\includegraphics[width=0.115\textwidth]{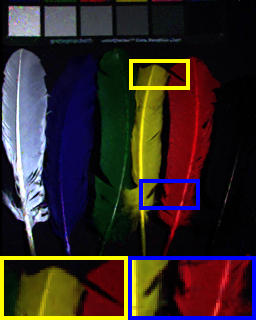}&\hspace{-1.5mm}
			\includegraphics[width=0.115\textwidth]{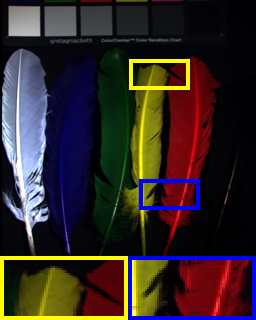}
			\\
			{PSNR: 13.96 dB} & {PSNR: 28.07 dB} & {PSNR: 28.59 dB}  & {PSNR: 32.70 dB}  & {PSNR: 33.97 dB}  & {PSNR: 33.76 dB}  & {PSNR: 35.83 dB} &{PSNR: Inf dB}\\
			
			\includegraphics[width=0.115\textwidth]{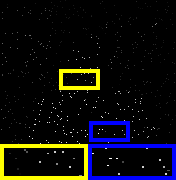}&\hspace{-1.5mm}
			\includegraphics[width=0.115\textwidth]{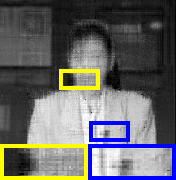}&\hspace{-1.5mm}
			\includegraphics[width=0.115\textwidth]{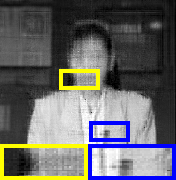}&\hspace{-1.5mm}
			\includegraphics[width=0.115\textwidth]{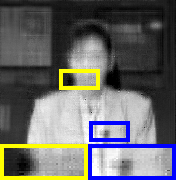}&\hspace{-1.5mm}
			\includegraphics[width=0.115\textwidth]{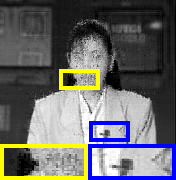}&\hspace{-1.5mm}
			\includegraphics[width=0.115\textwidth]{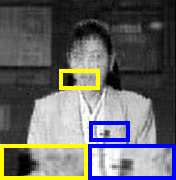}&\hspace{-1.5mm}
			\includegraphics[width=0.115\textwidth]{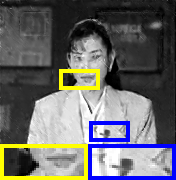}&\hspace{-1.5mm}
			\includegraphics[width=0.115\textwidth]{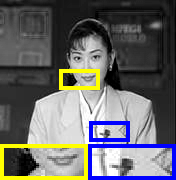}
			\\
			{PSNR: 7.25 dB} & {PSNR: 27.02 dB} & {PSNR: 27.18 dB}  & {PSNR: 26.44 dB}  & {PSNR: 27.68 dB}  & {PSNR: 27.70 dB}  & {PSNR: 29.64 dB} &{PSNR: Inf dB}\\

			{Observed} & {TNN} & {UTNN}  & {TCTV}  & {HLRTF}  & {LRTFR}  & {GHCF} &{GT}
		\end{tabular}
		{\caption{Experimental results from various multi-dimensional image completion methods. Top to the bottom: Color Image \emph{Peppers} (SR = 0.1), MSI \emph{Feathers} (SR = 0.05), and Video \emph{Akiyo} (SR = 0.02).}
			\label{fig: random}}
	\end{center}
	\vspace{-1.8em}
\end{figure*}

\vspace{-0.8em}
\subsection{Multi-Dimensional Data Completion Results}

Multi-dimensional data completion aims to recover missing information from incomplete observations, where missing entries may severely disrupt the underlying spatial and structural information. We evaluate GHCF for data both on regular meshgrids and beyond meshgrids to assess its recovery capability across different sampling geometries.

\subsubsection{Multi-Dimensional Data on Meshgrid}
To evaluate the recovery capability of GHCF on meshgrid under incomplete observations, we compare it with representative tensor completion methods TNN~\cite{zhang2014novel}, UTNN~\cite{song2020robust}, TCTV~\cite{wang2023guaranteed}, deep learning-based approach HLRTF~\cite{luo2022hlrtf}, and LRTFR~\cite{luo2023low}. The experiments are conducted on diverse multi-dimensional data, including color images\footnote{[Online]. Available: http://sipi.usc.edu/database/database.php/} (\emph{House}, \emph{Peppers}, and \emph{Plane}), MSIs\footnote{[Online]. Available:https://www.cs.columbia.edu/CAVE/databases/\\multispectral/} (\emph{Feathers}, \emph{Flowers}, and \emph{Toy}), and videos\footnote{[Online]. Available: http://trace.eas.asu.edu/yuv/} (\emph{Akiyo}, \emph{Container}, and \emph{News}) at sampling rates of 1\%, 2\%, 5\%, and 10\%.

\begin{table*}[ht!]
	\centering
	\footnotesize
	\setlength{\tabcolsep}{5pt}
	\renewcommand\arraystretch{1.11}
	\caption{Quantitative evaluation results of spatial transcriptomics completion based on different methods under different sampling rates (SRs). The \textbf{best} results are in bold and the \underline{second-best} results are underlined.}
	\scalebox{1.}{
		\newcommand{\srsep}{\hspace{1pt}}
		\begin{tabular}{
				>{\centering\arraybackslash}p{2cm} c 
				cc c cc c cc c cc c cc
			}
			\Xhline{0.8pt}
			
			\multirow{2}{*}{\makecell[c]{Dataset}} &
			\multirow{2}{*}{Method} &
			\multicolumn{2}{c}{SR=10\%} & \srsep &
			\multicolumn{2}{c}{SR=20\%} & \srsep &
			\multicolumn{2}{c}{SR=30\%} & \srsep &
			\multicolumn{2}{c}{SR=40\%} & \srsep &
			\multicolumn{2}{c}{SR=50\%} \\
			
			\cline{3-4}
			\cline{6-7}
			\cline{9-10}
			\cline{12-13}
			\cline{15-16}
			
			& &
			MSE$\downarrow$ & MTD$\downarrow$ & &
			MSE$\downarrow$ & MTD$\downarrow$ & &
			MSE$\downarrow$ & MTD$\downarrow$ & &
			MSE$\downarrow$ & MTD$\downarrow$ & &
			MSE$\downarrow$ & MTD$\downarrow$ \\
			
			\hline\hline
			
			\multirow{7}{*}{\makecell[c]{\emph{Mouse Brain}\\(2698 spots)}}
			& Observed
			& 6.998 & 183.6 &
			& 7.008 & 183.7 &
			& 7.010 & 183.7 &
			& 7.010 & 183.8 &
			& 7.006 & 183.7 \\
			
			& SEDR
			& 0.382 & 0.142 &
			& 0.345 & 0.134 &
			& 0.340 & 0.132 &
			& 0.336 & 0.131 &
			& 0.316 & 0.123 \\
			
			& STAGATE
			& 0.361 & 0.142 &
			& 0.314 & 0.123 &
			& 0.287 & 0.113 &
			& 0.263 & 0.104 &
			& 0.250 & 0.099 \\
			
			& FIST
			& 0.328 & 0.127 &
			& 0.297 & 0.116 &
			& 0.272 & 0.105 &
			& 0.242 & 0.093 &
			& 0.221 & 0.085 \\
			
			& GraphST
			& 0.541 & 0.223 &
			& 0.408 & 0.164 &
			& 0.351 & 0.141 &
			& 0.316 & 0.126 &
			& 0.294 & 0.117 \\
			
			& GNTD
			& \underline{0.308} & \underline{0.126} &
			& \underline{0.228} & \underline{0.113} &
			& \underline{0.194} & \underline{0.086} &
			& \underline{0.185} & \underline{0.078} &
			& \underline{0.177} & \underline{0.075} \\
			
			& GHCF
			& \textbf{0.271} & \textbf{0.103} &
			& \textbf{0.211} & \textbf{0.083} &
			& \textbf{0.184} & \textbf{0.073} &
			& \textbf{0.168} & \textbf{0.067} &
			& \textbf{0.159} & \textbf{0.064} \\
			
			\cline{1-16}
			
			\multirow{7}{*}{\makecell[c]{\emph{Mouse Kidney} \\ (1438 spots)}}
			& Observed
			& 8.081 & 174.8 &
			& 8.078 & 174.9 &
			& 8.034 & 174.1 &
			& 8.061 & 174.5 &
			& 8.052 & 174.4 \\
			
			& SEDR
			& 0.916 & 0.721 &
			& 0.860 & 0.543 &
			& 0.698 & 0.470 &
			& 0.584 & 0.449 &
			& 0.537 & 0.412 \\
			
			& STAGATE
			& 0.610 & \underline{0.346} &
			& 0.481 & 0.289 &
			& 0.414 & 0.237 &
			& 0.383 & 0.203 &
			& 0.346 & 0.186 \\
			
			& FIST
			& 0.687 & 0.418 &
			& 0.521 & \underline{0.263} &
			& 0.460 & \underline{0.232} &
			& 0.388 & \underline{0.196} &
			& 0.350 & \underline{0.174} \\
			
			& GraphST
			& 1.002 & 0.465 &
			& 0.676 & 0.332 &
			& 0.517 & 0.257 &
			& 0.458 & 0.230 &
			& 0.393 & 0.204 \\
			
			& GNTD
			& \underline{0.497} & 0.569 &
			& \underline{0.399} & 0.498 &
			& \underline{0.352} & 0.347 &
			& \underline{0.305} & 0.256 &
			& \underline{0.267} & 0.255 \\
			
			& GHCF
			& \textbf{0.421} & \textbf{0.226} &
			& \textbf{0.369} & \textbf{0.222} &
			& \textbf{0.331} & \textbf{0.188} &
			& \textbf{0.275} & \textbf{0.167} &
			& \textbf{0.242} & \textbf{0.141} \\
			
			\Xhline{0.8pt}
			
		\end{tabular}
		\label{tab:st}
	}
	\vspace{-0.7em}
\end{table*}

\begin{figure*}[ht!]
	\scriptsize
	\setlength{\tabcolsep}{2pt}
	\begin{center}
		\begin{tabular}{cccccccc}
			\includegraphics[width=0.090\textwidth]{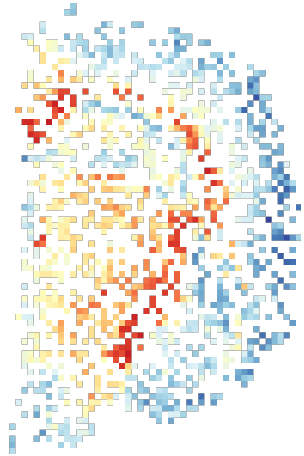} &
			\includegraphics[width=0.090\textwidth]{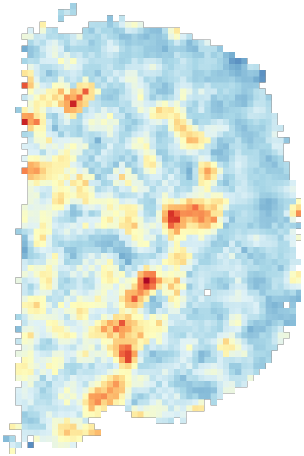} &
			\includegraphics[width=0.090\textwidth]{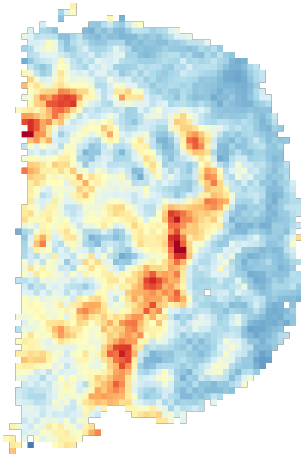} &
			\includegraphics[width=0.090\textwidth]{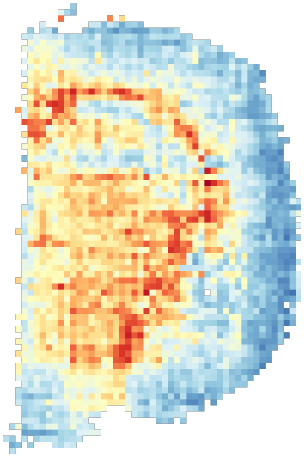} &
			\includegraphics[width=0.090\textwidth]{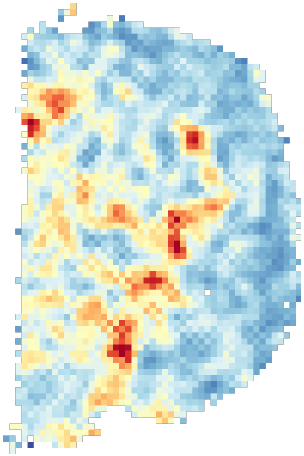} &
			\includegraphics[width=0.090\textwidth]{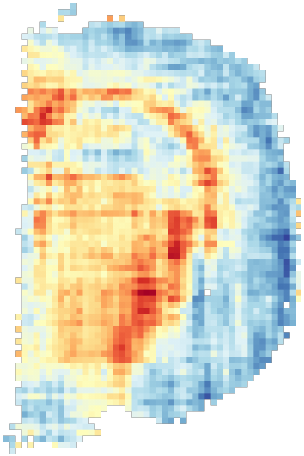} &
			\includegraphics[width=0.090\textwidth]{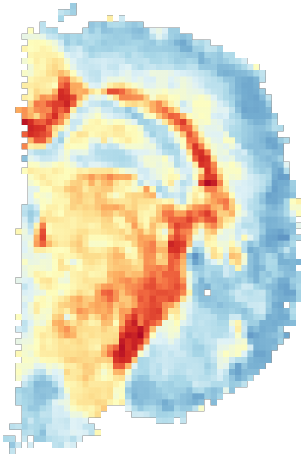} &
			\includegraphics[width=0.090\textwidth]{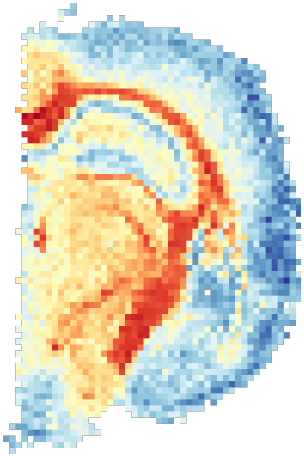}\\
			{MSE: 7.010} & {MSE: 0.336} & {MSE: 0.263}  & {MSE: 0.242}  & {MSE: 0.316}  & {MSE: 0.185}  & {MSE: 0.168} &{MSE: 0}\\
			\\[0.18cm]
			
			\includegraphics[width=0.117\textwidth]{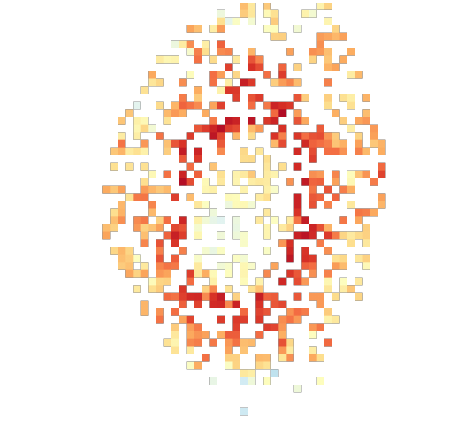} &
			\includegraphics[width=0.117\textwidth]{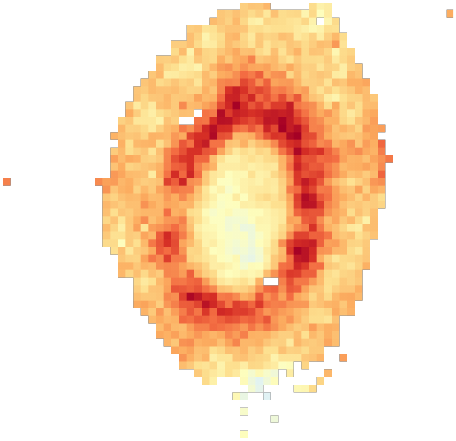} &
			\includegraphics[width=0.117\textwidth]{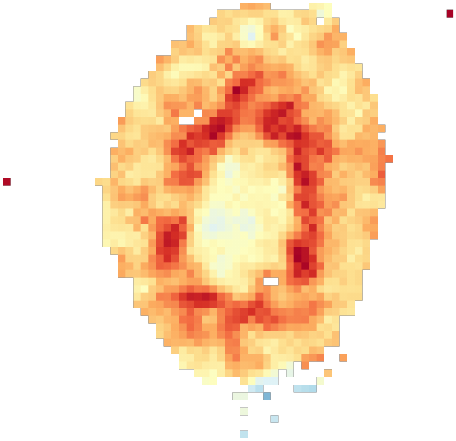} &
			\includegraphics[width=0.117\textwidth]{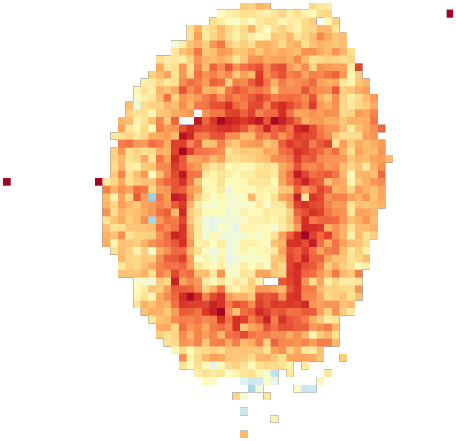} &
			\includegraphics[width=0.117\textwidth]{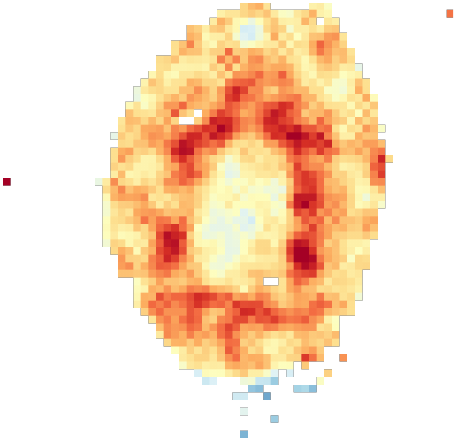} &
			\includegraphics[width=0.117\textwidth]{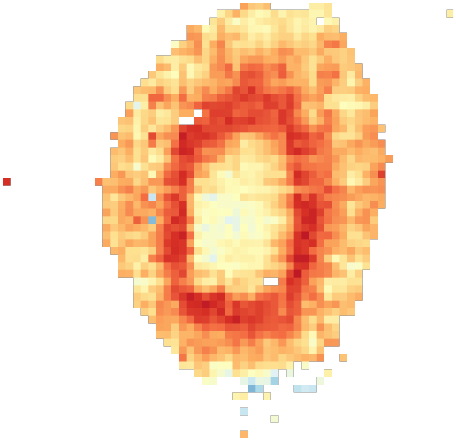} &
			\includegraphics[width=0.117\textwidth]{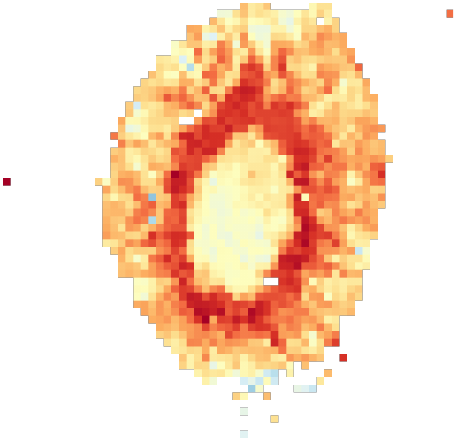} &
			\includegraphics[width=0.117\textwidth]{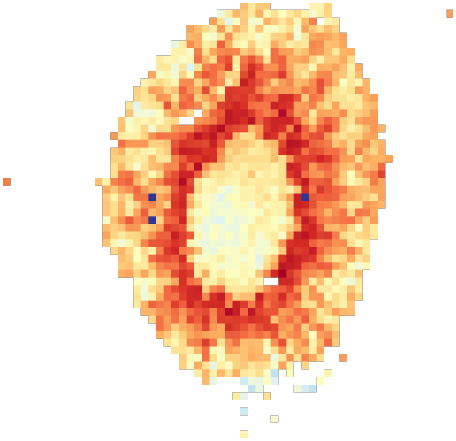}\\
			{MSE: 8.061} & {MSE: 0.584} & {MSE: 0.383}  & {MSE: 0.388}  & {MSE: 0.458}  & {MSE: 0.305}  & {MSE: 0.275} &{MSE: 0}\\
			{Observed} & {SEDR} & {STAGATE} & {FIST} & {GraphST} & {GNTD} & {GHCF} & {GT}
		\end{tabular}
		\caption{Visual comparison of spatial transcriptomics completion results with 40\% randomly sampled entries. The first and second rows show the reconstruction results for the \emph{mbp} gene in the mouse brain dataset and the \emph{kap} gene in the mouse kidney dataset, respectively.}
		\label{fig:st}
	\end{center}
	\vspace{-1.8em}
\end{figure*}

Table~\ref{Inpainting} reports that GHCF achieves the best PSNR, SSIM, and FSIM for every data type and sampling rate. Compared with conventional tensor decomposition methods, GHCF benefits from the continuous Gaussian-Hermite representation, which provides a more flexible characterization of the underlying data field beyond discrete tensor structures. Notably, the improvements over LRTFR show that GHCF goes beyond continuous factorization by introducing a frequency-aware Gaussian-Hermite function family that effectively captures diverse frequency components. The visual comparisons in Fig.~\ref{fig: random} further demonstrate that GHCF preserves sharper structures and produces  fewer artifacts, especially under severe missing conditions. These results validate that the proposed Gaussian-Hermite continuous fields can effectively exploit the intrinsic continuity of multi-dimensional signals for accurate data recovery on meshgrids.

\subsubsection{Multi-Dimensional Data Beyond Meshgrid}
\begin{table}[t!]
	\centering
	\caption{
		Effect of different derivative orders in the Gaussian--Hermite function family.
	}
	\label{tab:gh_derivative}
	
	\setlength{\tabcolsep}{4pt}
	\renewcommand{\arraystretch}{1.15}
	
	\begin{tabular}{ccccccc}
		\hline
		Dataset 
		& Derivative
		& PSNR$\uparrow$
		& SSIM$\uparrow$
		& UIQI$\uparrow$
		& SAM$\downarrow$
		& ERGAS$\downarrow$\\
		\hline
		\hline
		
		\multirow{3}{*}{\emph{PaviaU}}
		&  zeroth-order
		& 41.715
		& 0.952
		& 0.991
		& 0.271
		& 1.503\\
		
		& 1-st order
		& 42.116
		& 0.968
		& 0.996
		& 0.252
		& 1.486\\
		
		& 2-nd order
		& \textbf{42.629}
		& \textbf{0.979}
		& \textbf{0.998}
		& \textbf{0.249}
		& \textbf{1.440}\\
		
		\hline
		
		\multirow{3}{*}{\emph{WDC}}
		& zeroth-order
		& 40.181
		& 0.955
		& 0.994
		& 0.494
		& 1.903\\
		
		& 1-st order
		& 40.862
		& 0.964
		& 0.996
		& 0.447
		& 1.882\\
		
		& 2-nd order
		& \textbf{41.043}
		& \textbf{0.986}
		& \textbf{0.997}
		& \textbf{0.410}
		& \textbf{1.797}\\
		
		\hline
	\end{tabular}
	\vspace{-1.5em}
\end{table}
We further evaluate the capability of GHCF beyond meshgrids on spatial transcriptomics and color point clouds, whose observations are naturally distributed over irregular spatial domains.

Spatial transcriptomics completion aims to recover missing gene-expression values from incomplete spatial observations while preserving the underlying spatial organization of tissues. To evaluate the effectiveness of GHCF on this task, we conduct experiments on the \emph{Mouse Brain} and \emph{Mouse Kidney} datasets\footnote{[Online]. Available: https://support.10xgenomics.com/\\spatial-gene-expression/datasets/} \footnote{[Online]. Available: http://mousebrain.org/adolescent/} with randomly missing entries at sampling rates ranging from 10\% to 50\%. We compare GHCF with representative spatial transcriptomics completion methods, including deep learning-based methods (SEDR~\cite{xu2024unsupervised} and STAGATE~\cite{dong2022deciphering}), graph-based methods (FIST~\cite{li2021imputation}, GraphST~\cite{long2023spatially}, and GNTD~\cite{song2023gntd}).

As reported in Table~\ref{tab:st}, GHCF consistently achieves the best MSE and MTD across all sampling rates on both datasets, with particularly clear advantages under low sampling rates, demonstrating its ability to recover gene-expression patterns from limited observations. The visual comparisons in Fig.~\ref{fig:st} further show that GHCF reconstructs the spatial expression patterns of the \emph{mbp} and \emph{kap} genes closer to the ground truth, with more coherent tissue structures and fewer local distortions. These improvements benefit from the factorized Gaussian-Hermite representation, where the two-dimensional factor field captures spatially varying expression patterns over irregular tissue locations and the one-dimensional factor field characterizes cross-gene dependencies.

The superiority on spatial transcriptomics demonstrates the strong irregular-domain adaptability of GHCF, highlighting its capability to move beyond fixed meshgrids and directly model the underlying functional structures of irregularly sampled multi-dimensional data.
\vspace{-0.5em}


\section{Discussion}\label{sec_discussion}
\subsection{Contribution of Gaussian-Hermite Function Family}
We construct the Gaussian-Hermite function family by extending conventional Gaussian primitives with derivative components of different orders. To analyze the contribution of
these derivative components, we evaluate the representation performance by gradually increasing the derivative order from zero (Gaussian-only) to first-order and second-order
derivatives. The fusion results are reported in Table~\ref{tab:gh_derivative} on the
\emph{PaviaU} and \emph{WDC} datasets. 

\begin{figure}[!t]
	\centering
	\includegraphics[width=0.95\linewidth]{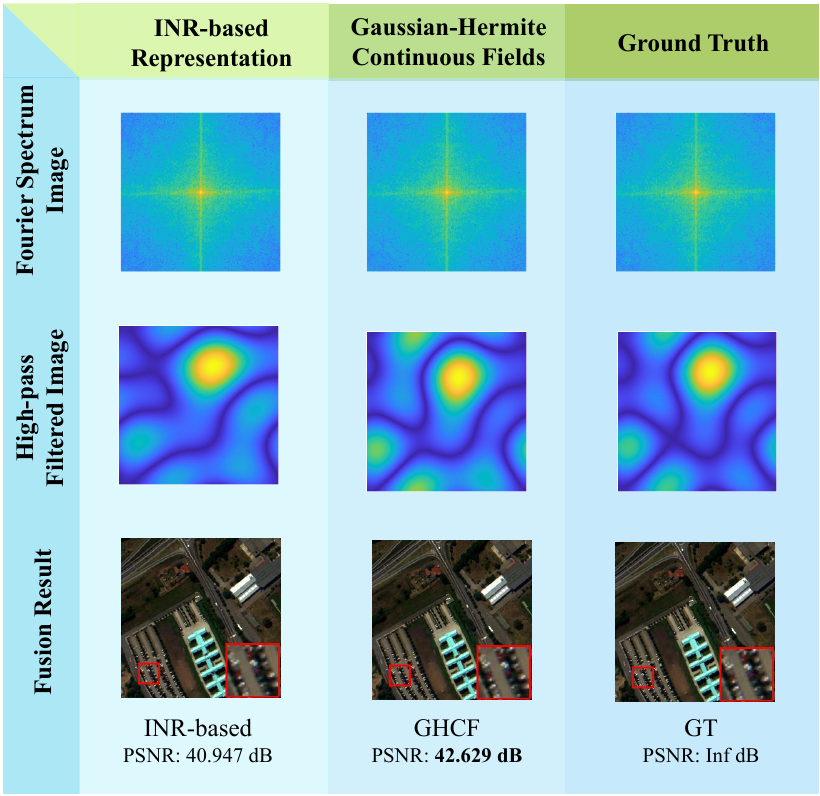}
	\caption{Comparison of the effectiveness and frequency representation produced by the INR-based method and GHCF. From top to bottom, the rows show the Fourier magnitude spectrum, the high-pass filtered image, and the reconstructed fusion result. The ground truth (GT) is provided for reference.}
	\label{fig:high-frequency}
	\vspace{-0.5em}
\end{figure}

As shown in Table~\ref{tab:gh_derivative}, incorporating derivative components consistently improves fusion performance over Gaussian primitives alone. While the zeroth-order (Gaussian-only) representation mainly captures smooth spatial-spectral variations, first-order derivatives enhance the modeling of local transitions and structural variations. Moreover, the second-order Gaussian-Hermite representation achieves the best performance across all metrics, indicating that higher-order derivatives provide stronger frequency-aware modeling capabilities and capture richer patterns. These results confirm that different derivative orders in the Gaussian-Hermite function family provide complementary information for accurate multi-dimensional data representation.

\vspace{-1em}

\subsection{Implicit Neural Representation \textbf{V.S.} Gaussian-Hermite Continuous Field}
To investigate the effectiveness of the proposed GHCF, we replace the Gaussian-Hermite function family with an INR. As shown in Fig.~\ref{fig:high-frequency}, GHCF consistently achieves better fusion results than the INR-based variant, demonstrating the advantage of the Gaussian-Hermite function family over generic neural representations. Furthermore, the high-pass filtered results reveal that GHCF recovers frequency components that are more consistent with the ground truth, preserving more structures and details than the INR-based variant. Although INR provides a flexible functional parameterization, it lacks explicit frequency-aware structures and relies on the implicit optimization of neural networks to capture complex variations. In contrast, GHCF introduces Gaussian primitives and derivative components to explicitly characterize different frequency patterns, enabling a more effective representation of both smooth variations and high-frequency details. This observation indicates that the proposed GHCF can better preserve fine structures and recover high-frequency information. These results verify that the superiority of GHCF does not simply originate from continuous functional modeling, but also benefits from the carefully designed frequency-aware Gaussian-Hermite representation.
\begin{figure}[hbt!]
	\centering
	\setlength{\tabcolsep}{0pt}
	\begin{tabular}{@{}ccc@{}}
		\includegraphics[width=0.33\columnwidth]{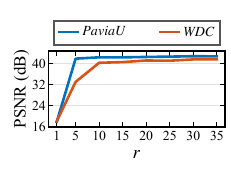} &
		\includegraphics[width=0.33\columnwidth]{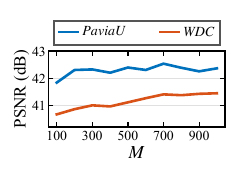} &
		\includegraphics[width=0.33\columnwidth]{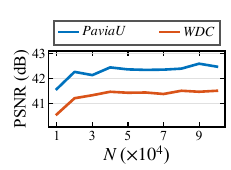} \\[-0.5em]
		\multicolumn{3}{c}{\scriptsize (a) HSI-MSI Fusion} \\
		\vspace{-0.5em}
		\includegraphics[width=0.33\columnwidth]{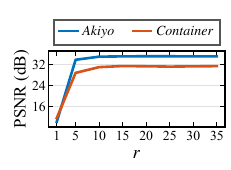} &
		\includegraphics[width=0.33\columnwidth]{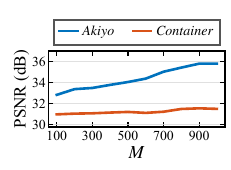} &
		\includegraphics[width=0.33\columnwidth]{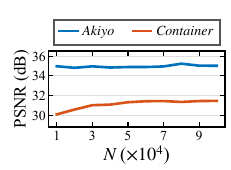} \\
		\multicolumn{3}{c}{\scriptsize (b) Completion}
		\vspace{-0.2em}
	\end{tabular}
	\caption{Sensitivity of GHCF to the latent rank $r$, the number $M$ of 1D Gaussian--Hermite primitives, and the number $N$ of 2D Gaussian--Hermite primitives. (a) HSI--MSI fusion. (b) Completion.}
	\label{fig:param_rmn}
	\vspace{-1em}
\end{figure}

\begin{figure}[ht!]
	\centering
	\setlength{\tabcolsep}{0pt}
	\begin{tabular}{@{}ccc@{}}
		\includegraphics[width=0.33\columnwidth]{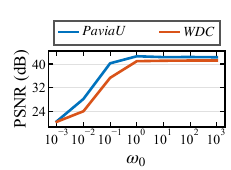} &
		\includegraphics[width=0.33\columnwidth]{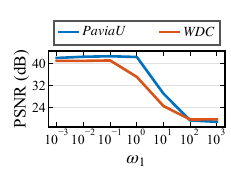} &
		\includegraphics[width=0.33\columnwidth]{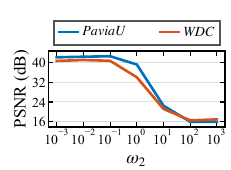} \\
		
		\includegraphics[width=0.33\columnwidth]{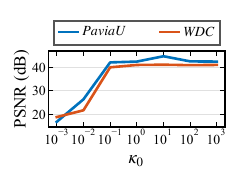} &
		\includegraphics[width=0.33\columnwidth]{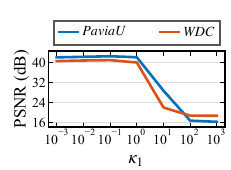} &
		\includegraphics[width=0.33\columnwidth]{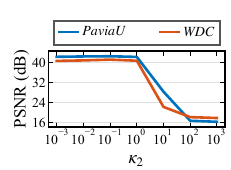} \\
	\end{tabular}
	\caption{Sensitivity of GHCF to the aggregation weights in HSI--MSI fusion. (a) 2D factor weights $\{\omega_u\}_{u=0}^2$. (b) 1D factor weights $\{\kappa_v\}_{v=0}^2$.}
	\label{fig:param_weights}
	\vspace{-1em}
\end{figure}

\subsection{Sensitivity Analysis of Parameters}
We analyze the sensitivity of GHCF by varying one hyperparameter at a time and reporting PSNR on representative datasets for each task\footnote{Additional parameter sensitivity analyses are provided in the supplementary material.}. Fig.~\ref{fig:param_rmn} examines the latent rank $r$ and the numbers of 1D and 2D primitives, $M$ and $N$, for HSI-MSI fusion and multi-dimensional data completion. The rank $r$ controls the capacity of low-rank coupling. Fusion and completion performance saturates around $[10, 15]$. The effects of $M$ and $N$ reveal different capacity requirements across tasks. Fusion is relatively insensitive to $M$, whereas completion benefits from larger $M$. For $N$, performance generally saturates beyond approximately $5\times10^4$ spatial primitives, with only minor fluctuations thereafter. These trends reflect different capacity requirements across tasks. Accordingly, we select parameters from stable high-PSNR regions for each task to balance representation capacity and model complexity.

Fig.~\ref{fig:param_weights} illustrates the effects of aggregation weights on HSI-MSI fusion. The zeroth-order weights $\omega_0$ and $\kappa_0$ yield better results at moderate-to-large values, while the derivative weights $\omega_1$, $\omega_2$, $\kappa_1$, and $\kappa_2$ perform best around $10^{-1}$. Excessively large derivative weights degrade performance, highlighting the importance of appropriate weighting across derivative orders.

\section{CONCLUSION}\label{sec_con}
In this article, we proposed Gaussian-Hermite Continuous Fields (GHCF), a continuous and frequency-aware representation paradigm for multi-dimensional data. By factorizing the multivariate function underlying observed data into low-dimensional functional factor fields and parameterizing these fields with the orthogonal Gaussian–Hermite function family, GHCF combines the compact structural modeling of tensor factorization with an explicit analytical continuous representation. The Gaussian–Hermite function family consists of the Gaussian primitives and their derivatives, and is capable of accurately representing frequency components across a wide spectrum, particularly those high-frequency components that are difficult to handle. The established approximation result provides a theoretical foundation for its expressive capacity, while the weighted orthogonality of the Gaussian-Hermite function family explains its ability to represent complementary frequency components. Experiments on fusion, reconstruction, and completion (on and beyond meshgrids) consistently demonstrated the effectiveness and versatility of GHCF across different data modalities and observation models.

\bibliographystyle{IEEEtran}
\bibliography{reference}

\vspace{-1cm}
\begin{IEEEbiography}
	[{\includegraphics[width=1in,height=1.25in,clip,keepaspectratio]{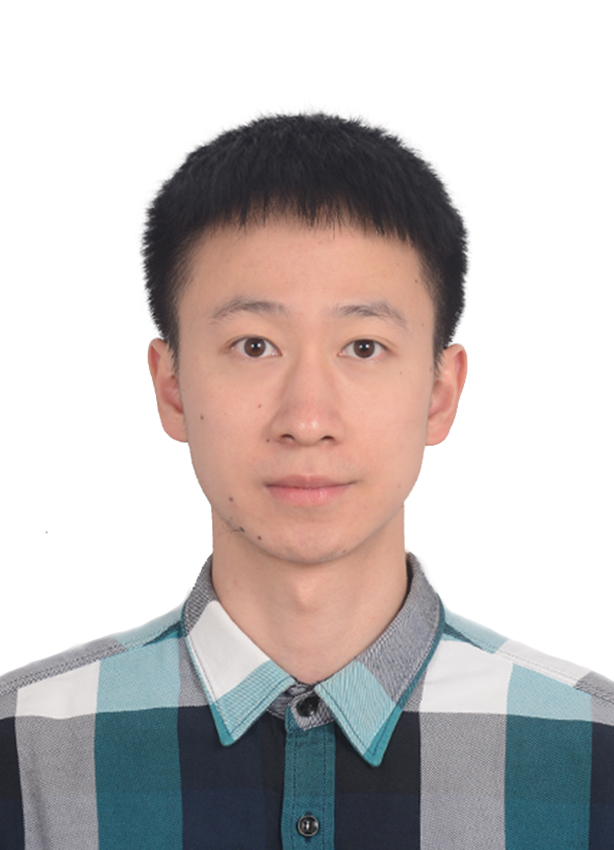}}]{Hao Peng} received the B.S. degree from the College of Science, Sichuan Agricultural University (SAU), Ya'an, China, in 2023. He is currently pursuing the Ph.D. degree with the School of Mathematical Sciences, University of Electronic Science and Technology of China (UESTC), Chengdu, China.
	
	His research interests include high-dimensional data processing, tensor modeling and computing, and deep learning.
\end{IEEEbiography}

\vspace{-1cm}
\begin{IEEEbiography}
	[{\includegraphics[width=1in,height=1.25in,clip,keepaspectratio]{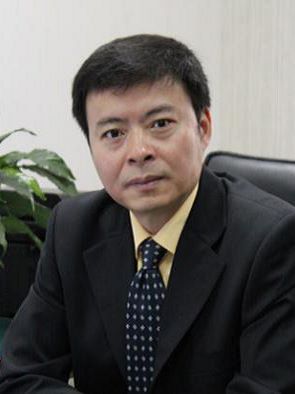}}]{Ting-Zhu Huang} received the B.S., M.S., and Ph.D. degrees in computational mathematics from the Department of Mathematics, Xi'an Jiaotong University, Xi'an, China, in 1986, 1992, and 2001, respectively. 
	
	He is currently a Professor with the School of Mathematical Sciences, University of Electronic Science and Technology of China, Chengdu, China. His research interests include scientific computation and applications, numerical algorithms for image processing, numerical linear algebra, preconditioning technologies, and matrix analysis with applications. 
	
	Dr. Huang is an Editor of The Scientific World Journal, Advances in Numerical Analysis, the Journal of Applied Mathematics, the Journal of Pure and Applied Mathematics: Advances in Applied Mathematics, and the Journal of Electronic Science and Technology (China).
\end{IEEEbiography}

\vspace{-1cm}
\begin{IEEEbiography}
	[{\includegraphics[width=1in,height=1.25in,clip,keepaspectratio]{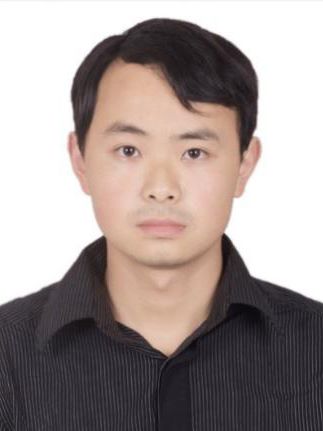}}]{Xi-Le Zhao} (Senior Member, IEEE) received the M.S. and Ph.D. degrees from the University of Electronic Science and Technology of China (UESTC), Chengdu, China, in 2009 and 2012. He worked as a post-doc with Prof. M. Ng at Hong Kong Baptist University from 2013 to 2014. He worked as a visiting scholar with Prof. J. Bioucas Dias at University of Lisbon from 2016 to 2017. 
	
	He is currently a Professor with the School of Mathematical Sciences, UESTC. His research interests include image processing, machine learning, and scientific computing. More information can be found on his homepage \url{https://zhaoxile.github.io/}.
\end{IEEEbiography}

\vspace{-1cm}
\begin{IEEEbiography}
	[{\includegraphics[width=1in,height=1.25in,clip,keepaspectratio]{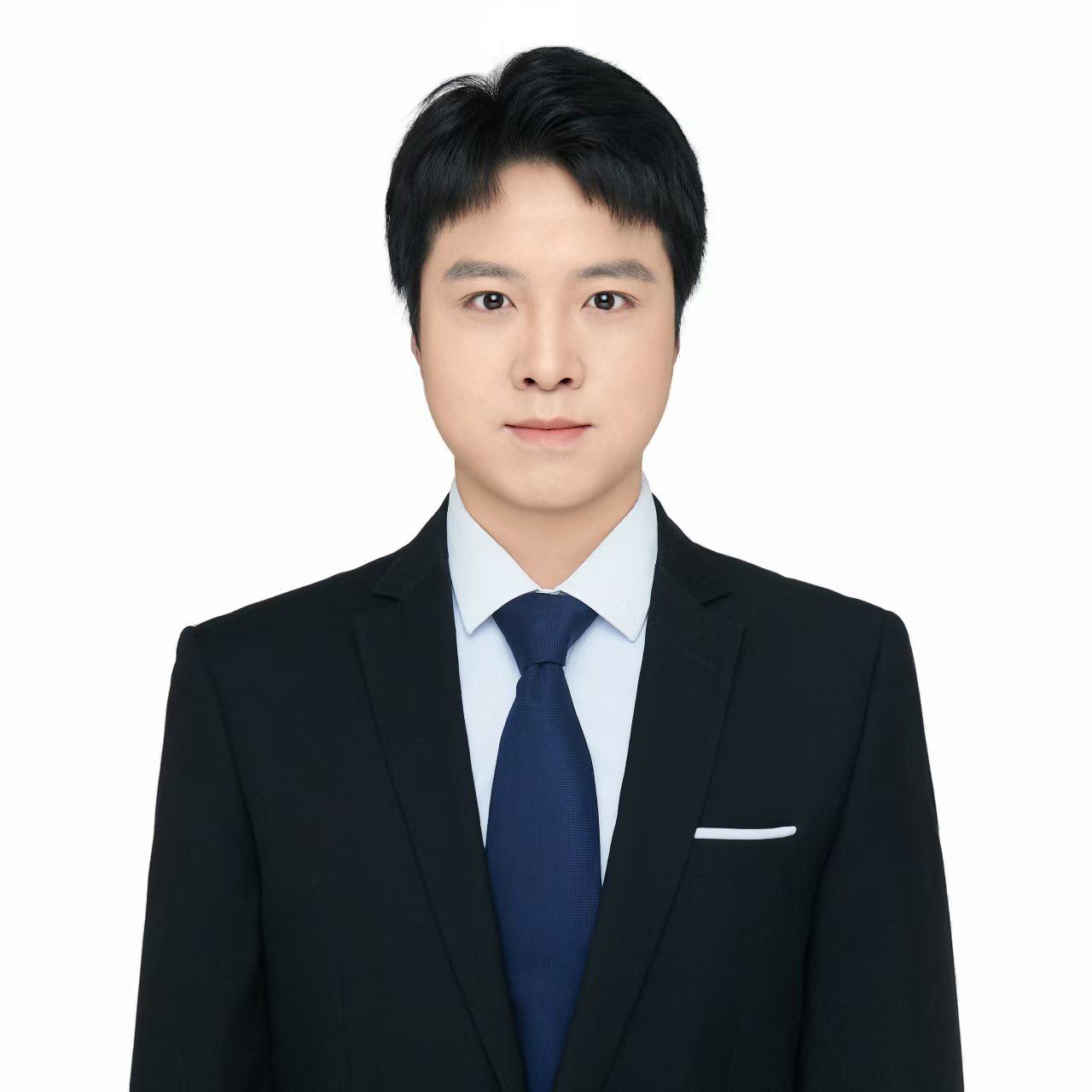}}]{Wei-Hao Wu}  received the B.S. degree from the School of Mathematical Sciences, University of Electronic Science and Technology of China, Chengdu, China, in 2021, where he is currently pursuing the Ph.D. degree. 
	
	His research interests include model-based tensor modeling and unsupervised learning for low-level visual tasks, such as inpainting and denoising.
\end{IEEEbiography}

\vspace{-1cm}
\begin{IEEEbiography}
	[{\includegraphics[width=1in,height=1.25in,clip,keepaspectratio]{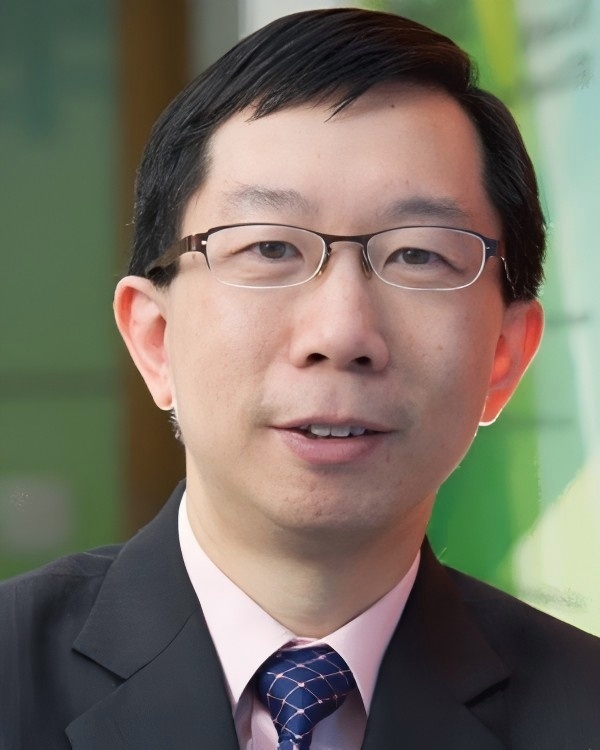}}]{Michael K. Ng} (Senior Member, IEEE) received the B.Sc. and M.Phil. degrees from The University of Hong Kong, Hong Kong, in 1990 and 1992, respectively, and the Ph.D. degree from The Chinese University of Hong Kong, Hong Kong, in 1995. He was a Research Fellow with the Computer Sciences Laboratory, The Australian National University, Canberra, Australia, from 1995 to 1997; and an Assistant/Associate Professor with The University of Hong Kong from 1997 to 2005. He was the Chair Professor with the Department of Mathematics, Hong Kong Baptist University, Hong Kong, from 2006 to 2019. He was the Chair Professor with the Research Division of Mathematical and Statistical Science, The University of Hong Kong, from 2019 to 2023. He is currently the Chair Professor of mathematics and data science with Hong Kong Baptist University. His research interests include bioinformatics, image processing, scientific computing, and data mining. Dr. Ng is selected for the 2017 Class of Fellows of the Society for Industrial and Applied Mathematics. He received the Feng Kang Prize for his significant contributions to scientific computing. He serves on the editorial board member for several international journals.
\end{IEEEbiography}

\end{document}